\pdfoutput=1
\documentclass[letterpaper]{article}

\usepackage{preprint}

\definecolor{linkblue}{rgb}{0.21,0.49,0.74}
\usepackage[pagebackref,breaklinks,colorlinks,allcolors=linkblue]{hyperref}

\title{DejaWorld: Scaling Action-Conditioned World Models\\ through In-Context Dynamics Grounding}

\author{\normalsize \textbf{Zheng Cao}$^{*}$, \textbf{Yuncong Yang}$^{*\dagger}$, \textbf{Jiaben Chen},\\
  \normalsize \textbf{Kushaan Naskar}, \textbf{Haoyu Zhen}, \textbf{Chuang Gan}\\[0.3em]
  \normalsize UMass Amherst\\[0.1em]
  \normalsize \texttt{zhengcao2004@gmail.com}\\[0.3em]
  \normalsize Project page: \url{https://dejaworld.github.io}
}

\date{}

\makeatletter
\patchcmd{\@maketitle}{\null\vskip 2em}{\null}{}{\PackageWarning{preprint}{title block not patched}}
\patchcmd{\@maketitle}{\vskip 1em{\large \@date}}{}{}{\PackageWarning{preprint}{title block not patched}}
\patchcmd{\@maketitle}{\LARGE \@title}{\LARGE\bfseries \@title}{}{\PackageWarning{preprint}{title not set bold}}
\makeatother

\begin{document}
\maketitle
\begingroup\renewcommand{\thefootnote}{}\footnotetext{$^{*}$Equal contribution. $^{\dagger}$Project lead.}\endgroup
\begin{abstract}
Scaling action-conditioned world models across robots and environments requires interpreting what actions mean in each setup. The same numerical command can produce different visual consequences across embodiments, camera configurations, and control conventions, complicating both learning from heterogeneous robot data and adaptation to unfamiliar setups. We introduce DejaWorld, a framework for training and adapting action-conditioned video world models through in-context dynamics grounding. During training, DejaWorld learns to select relevant video–action examples from each query’s setup and use them as context for prediction, enabling a shared model to learn across heterogeneous robot data. At inference time, the same mechanism enables in-context adaptation to unseen setups without parameter updates or dedicated calibration. Experiments show that prediction quality improves as experience accumulates during deployment. Policy experiments further show that DejaWorld improves task success by enabling a GPT-based vision-language policy to preview the visual consequences of candidate actions before deciding which to execute. DejaWorld thus extends world-model scaling beyond training, turning accumulated experience into more accurate predictions and better robot decisions.
\end{abstract}

\begin{figure*}[t]
  \centering
  \includegraphics[width=\linewidth]{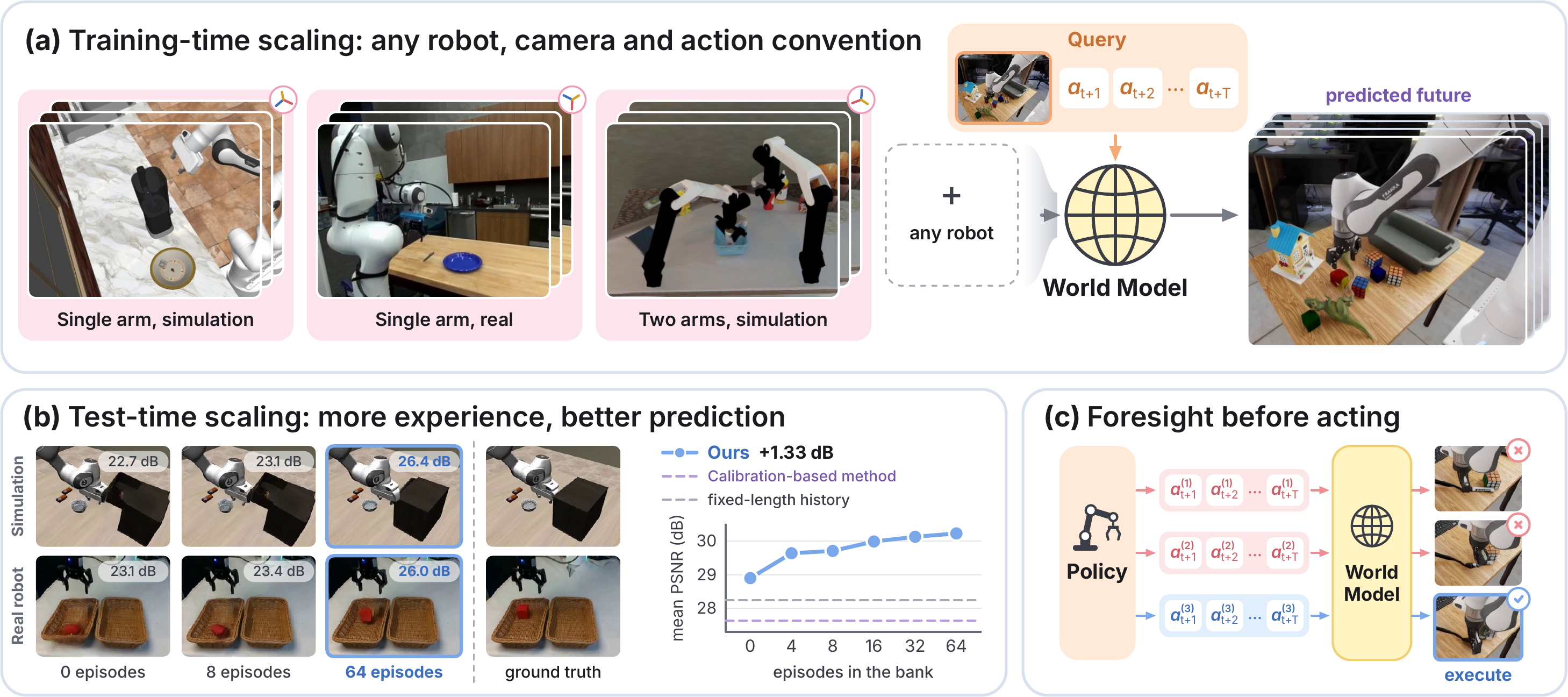}
  \caption{
    DejaWorld scales with experience at both training and test time.
    (a)~Training-time scaling: one model learns from heterogeneous recordings of any robot, camera, and action convention.
    (b)~Test-time scaling: predictions keep improving as experience accumulates during deployment while the model
    stays frozen (curve: mean PSNR on LIBERO-Pro2.0).
    (c)~Inference-time scaling through planning: the policy proposes several candidate action chunks, the world model
    imagines the outcome of each, and the policy executes the chunk whose imagined outcome succeeds.
  }
  \label{fig:teaser}
\end{figure*}
\section{Introduction}
\label{sec:intro}
Recent advances in action-conditioned video world models have demonstrated promising capabilities in simulating the visual consequences of robot actions~\cite{unisim2023,irasim2024,ctrlworld2025,dreamdojo2026}, offering a foundation for evaluating candidate actions before execution~\cite{visualforesight2018,gpc2025}. Yet a numerical robot action has no universal visual meaning~\cite{yang2026syncworld}. The same translation command may appear as leftward motion in one camera view and rightward motion in another, while differences in embodiment, control conventions, and contact conditions further alter its effects on the scene. To reliably guide robot decisions, a world model must therefore interpret actions in the context of the current setup, anticipating how they move the gripper, establish contact, and affect surrounding objects.

This setup dependence poses a fundamental challenge for scaling action-conditioned world models across heterogeneous robot data~\cite{oxe2024,khazatsky2024droid,hma2025} and adapting them to unfamiliar environments~\cite{vlaw2026,worldvlaloop2026}. Learning from heterogeneous data requires a shared model to capture different action--visual relations, while adaptation requires interpreting actions in a previously unseen setup. In both cases, the current observation and numerical controls alone may leave the relevant correspondence ambiguous. On the other hand, past video--action interactions can provide concrete grounding evidence: they show what the robot did and how the observed scene changed in response. Learning to interpret actions through such evidence~\cite{trajworld2025,wang2026context} offers a common mechanism for both learning across diverse setups and adapting to new ones. SyncWorld~\cite{yang2026syncworld} demonstrates the value of visual calibration and ordinary interaction history for establishing action--visual correspondences. However, restricting interaction context to a fixed recent-history window leaves potentially useful evidence inaccessible once it falls outside the retained history. An earlier grasp or rotation, possibly from another episode, may be more informative for the next prediction than the most recent frames. As interaction experience accumulates, the challenge is therefore not simply to retain more history, but to learn which past interactions are relevant to each prediction and how to use them to interpret the proposed actions.

To address these challenges, we introduce \textbf{DejaWorld}, a framework for training and adapting action-conditioned video world models through \emph{in-context dynamics grounding}.
During training, a shared generator learns across heterogeneous robot setups, using selected video--action examples from each query's setup to interpret proposed actions and predict their visual consequences. These examples can be non-contiguous and drawn from multiple episodes of that setup, providing grounding evidence beyond a continuous recent history. To select informative context, we train a query-dependent selector using feedback from the generator's prediction error under different historical contexts. Training alternates between the selector and generator, teaching the system both which interactions to select and how to use them for prediction.

At deployment, the same mechanism enables in-context adaptation to unseen setups without parameter updates or a dedicated calibration sequence~\cite{yang2026syncworld}. To make this mechanism useful as experience accumulates, DejaWorld maintains a growing experience bank containing history interactions of the current episode, together with recordings from earlier episodes in the same setup. For each prediction, the selector retrieves examples relevant to the current query, combining visual observation, proposed actions, and end-effector pose. Newly recorded interactions expand the evidence available for subsequent predictions, allowing the model to draw on experience accumulated throughout deployment. This provides an additional axis for scaling action-conditioned world models: the interaction experience available to a trained model.
Experiments on held-out interaction queries show that video prediction quality improves as the experience bank grows (\cref{fig:teaser}). Rather than relying on further parameter updates, DejaWorld benefits from additional experience through the grounding mechanism learned during training.

Beyond video prediction, we integrate DejaWorld into the decision loop of a GPT-based vision-language policy.
Before acting, the policy can preview the future video predicted by DejaWorld for a proposed action plan and decide whether to execute or revise the plan.
Manipulation experiments show that this prediction-guided action selection improves task success rates, translating DejaWorld's visual foresight into better robot decisions.
DejaWorld thus connects learning from heterogeneous robot data with experience-based adaptation and better action selection, allowing the benefits of interaction grounding to extend from prediction to robot decision-making.
In summary, our contributions are threefold:
\begin{itemize}
  \item We introduce \textbf{DejaWorld}, an in-context dynamics grounding{} training and adapting framework that learns to select and use historical video--action interactions to interpret setup-dependent action--visual relations, enabling shared world-model training across heterogeneous robot data.

  \item We demonstrate \textbf{in-context adaptation to unseen setups without parameter updates or dedicated calibration}, with prediction quality improving as interaction experience accumulates.
  
    \item We demonstrate \textbf{improved policy success on manipulation tasks} by enabling a GPT-based vision-language policy to evaluate and select action plans using DejaWorld's predicted videos.
\end{itemize}

\section{Related Work}
\label{sec:related}

\paragraph{Action-conditioned world models.}
Action-conditioned video world models predict future frames from the current observation and a sequence of actions~\cite{visualforesight2018,unisim2023,irasim2024,ctrlworld2025}.
They often turn pretrained video generators~\cite{cosmos2025,nvidia2026cosmos3,wan2025} into interactive world models~\cite{vid2world2025}, and recent work extends them across embodiments, camera views, and data sources~\cite{hma2025,enerverseac2025,dreamdojo2026}.
They support policy evaluation~\cite{worldgym2025,worldeval2025,tseng2025scalable,veoeval2025} and policy improvement through imagined rollouts~\cite{worldgymnast2026,wovr2026} or inference-time action ranking~\cite{gpc2025}.
Most are trained for fixed embodiments and action coordinate frames, so the action--visual mapping is learned into their parameters.
DejaWorld instead infers this mapping at test time from recorded video--action interactions of the query's setup.

\paragraph{In-context learning for world models.}
World models have used in-context learning to handle heterogeneous sensors and actuators~\cite{trajworld2025} and to adapt to a simple control environment from context transitions~\cite{oswm2024}; Wang~\etal~\cite{wang2026context} analyze how context length and environment diversity give rise to this ability.
ICWM~\cite{icwm2026} applies the idea to robot policies, inferring the system configuration from a short history of task-agnostic interactions.
Other world models adapt to a new setup by updating parameters on its data~\cite{adaworldpolicy2026,vlaw2026,worldvlaloop2026} or take an explicit action representation as input~\cite{enerverseac2025,vap2025,bridgev2w2026,dexwm2025}.
Closest to our work, SyncWorld~\cite{yang2026syncworld} infers the action--visual mapping in context from a dedicated calibration sequence and recent interaction history.
DejaWorld instead draws its context from a growing experience bank, selecting natural interactions relevant to each query, with no calibration sequence and no restriction to the recent window.

\paragraph{Memory and experience.}
Memory-augmented video generation retrieves earlier frames of the sequence being generated to keep it consistent, selecting them by camera-view overlap~\cite{contextasmemory2025}, pose~\cite{ctrlworld2025}, or scene geometry and future actions~\cite{memworld2026}.
Robot learning also draws on experience beyond task demonstrations, including self-supervised interaction~\cite{visualforesight2018}, play~\cite{lynch2019play,playworld2026}, and self-improvement from a robot's own data~\cite{robocat2023,soar2024}.
These works use experience as training data, while policies also use it at test time through learned memory~\cite{t2mem2026} or in-context examples~\cite{mimicdroid2025}.
DejaWorld brings experience to the world model at test time, retrieving video--action segments from the current and earlier episodes of the same setup as evidence of how actions take effect there; we study how prediction improves as this experience grows under a fixed context budget.

\section{Method}
\label{sec:method}

\begin{figure*}[t]
  \centering
    \includegraphics[width=\textwidth]{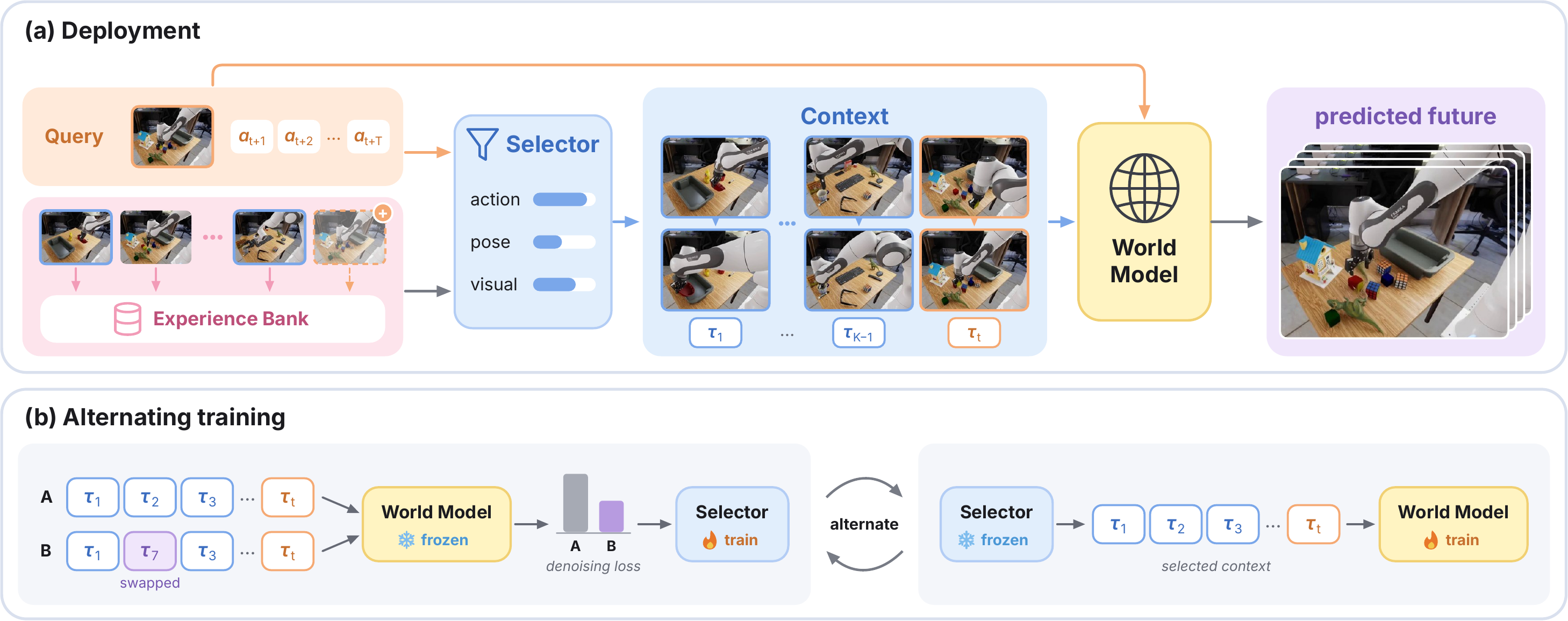}
  \caption{\textbf{The DejaWorld framework.}
    (a)~At deployment, each query (an anchor frame with future actions) is grounded in retrieved history: the frozen
    selector retrieves up to $K - 1$ informative segments $\tau_1,\ldots,\tau_{K-1}$ from the experience bank; with
    the segment next to the anchor, $\tau_t$ (orange), they form the context of the frozen world model. Each segment is
    shown by its first and last frame. The episode then joins the bank, which keeps growing during deployment.
    (b)~Training alternates two steps. Selector step (left): the selector picks a context A for a query, and a change
    of its weights gives a second context B, in which one segment is swapped. The frozen world model denoises the
    query under both; the two denoising losses (bars) show which context serves the prediction better, and the
    weights of the selector are updated to prefer it. World-model step (right): with the selector frozen, the world
    model trains on the contexts it selects.}
    \label{fig:method}
\end{figure*}

DejaWorld consists of a query-dependent context selector and an
action-conditioned video world model, supported by a setup-specific
experience bank (\cref{fig:method}).
Given the current observation, proposed actions, and end-effector
pose, the selector constructs a compact context from recorded
video--action interactions, and the generator predicts the future
video conditioned on this context.
We refer to this as \emph{in-context dynamics grounding}.
The two components are trained in alternation: the selector learns
from the generator's denoising loss under alternative contexts, while the generator
learns to predict from the selected interactions.
At deployment, both components remain frozen as newly recorded
interactions expand the experience bank.

\subsection{Experience-Conditioned Video Prediction}
\label{sec:formulation}
\paragraph{Dynamics Grounding from Interactions}
We group recordings by \emph{setup}, defined by the robot embodiment,
camera configuration, and action coordinate convention. For a query from a given setup, a historical interaction segment $\tau_i=(V_i,A_i)$ pairs observed video with the actions executed during it.
It records the action--visual relation of its setup: how the arm moves in the image, how the gripper responds, and how contact affects an object. The experience bank $\mathcal{E}_t=\{\tau_i\}$ collects these segments, together with robot-state and recording metadata.
It contains the segments of the current episode observed before the query and the segments of other episodes recorded in the same setup.

Let $I_t$ denote the current observation, which we call the \emph{anchor frame}, $A_t=(a_{t+1},\ldots,a_{t+H})$ the proposed actions for the future segment, and $q_t$ the end-effector pose at the anchor frame.
These define the query $\mathcal{Q}_t=(I_t,A_t,q_t)$; the future video is the prediction target.
A retrieval function $R_\phi$ selects a grounding context $\mathcal{C}_t$ of at most $K$ segments from the bank, and an action-conditioned generator $W_\theta$ predicts the future video given this context:
\begin{equation}
  \begin{aligned}
    \mathcal{C}_t &= R_\phi(\mathcal{Q}_t,\mathcal{E}_t;K), \\
    I_{t+1:t+H} &\sim W_\theta(\,\cdot\mid I_t,A_t,\mathcal{C}_t).
  \end{aligned}
  \label{eq:experience-wm}
\end{equation}
The grounding context contains past video and the actions that produced it, showing the model what actions do in the current setup.
The target future, the video that actually follows the query, is used only as the training target.

\subsection{Query-Dependent Context Selection}
\label{sec:method-selector}
\paragraph{Query--segment scoring} Different proposed actions can require different grounding evidence even from the same anchor frame.
To predict a forward reach, the model needs past segments in which the arm moves forward under the same camera.
To predict a wrist rotation or a gripper closure, it needs segments that show a rotation or a grasp.
We use \emph{dynamics relevance} to describe how well a past interaction can guide the action--visual prediction at hand.
Several observable cues help find such interactions.

\noindent \emph{Action evidence.}
We match candidate segments to the query by action similarity.
We describe an action sequence by the end-effector translation and rotation it accumulates step by step and by its gripper open/close state.
The action distance between the proposed actions and the actions recorded in a candidate segment is the difference between these trajectories.
We also compute this distance on shorter parts of the sequence, so that a segment matching only one part of the proposed motion, such as the grasp in a reach followed by a grasp, can still be retrieved.

\noindent \emph{Visual and state evidence.}
Besides the action distance, we score each candidate by three further similarities to the query: the appearance of its first frame and of the anchor frame in the third-person view and in the wrist view, both compared on DINOv2~\cite{oquab2024dinov2} features, and the end-effector pose at its start and at the anchor frame.
The descriptor also holds a few attributes of the candidate, such as whether it comes from the current episode (Appendix~\ref{sec:supp-selector}).

We summarize these comparisons in a query--segment descriptor $x(\mathcal{Q}_t,\tau_i)$ and use a shared learned scorer
\begin{equation}
  r_\phi(\mathcal{Q}_t,\tau_i)=\phi^\top\operatorname{std}\big(x(\mathcal{Q}_t,\tau_i)\big).
  \label{eq:context-score}
\end{equation}
The coefficients are shared across queries; each score depends on the requested actions and observed situation through its descriptor.
This ranking locates historical evidence for dynamics grounding.
The generator subsequently interprets the selected videos and their aligned actions to predict the query's future.

\paragraph{Constructing Grounding Context}
\label{sec:method-context}

We construct the context in three steps.
First, the target future video and any recording that overlaps it are excluded from the experience bank.
Second, the adjacent segment $\tau_t$, which ends at the anchor frame, is always included; it shows the current state of the scene.
Finally, we fill the remaining budget from the scorer's ranking, skipping segments that overlap selected evidence, repeat footage, or exceed the per-recording limit. Each selected example enters as a complete video--action segment, retaining the association between a control and its observed effect. The examples can be non-contiguous and drawn from different episodes, so the query can use interactions observed at different times. The total budget $K$ includes the adjacent segment and retrieved evidence. The bank can grow independently of this budget: additional experience expands the available evidence of action--visual relations while each prediction reads a compact context.

\subsection{Learning and Adapting with Grounding Context}
\label{sec:method-model}
\label{sec:method-training}

\paragraph{Learning grounded predictions.}
The generator builds on a pretrained video generation backbone and conditions video prediction on robot actions.
Multi-view observations include third-person and wrist views.
Selected historical frames remain clean conditioning evidence with their aligned actions; the generator attends to them while denoising the query's future-video tokens.
The adjacent segment is placed last among the context segments, and temporal tags distinguish recent observations from retrieved experience.
Training uses the backbone's existing future-prediction objective, teaching the model to interpret actions through the examples supplied as grounding context.
To keep the model from memorizing a fixed action convention, we follow SyncWorld~\cite{yang2026syncworld} and apply one random change of the action coordinates to the query and to all segments of its context in each training sample: the axes of the end-effector frame are permuted and their signs flipped, and the translation is scaled, while the video is unchanged.
A numerical action then has no fixed meaning across samples, and the model can only resolve it from the context (Appendix~\ref{sec:supp-augmentation}).

\paragraph{Updating the selector.}
\label{sec:method-value}
Each selector update has two stages, both with the generator frozen.
In the first stage, we collect comparisons.
For each query, the current scorer selects a context $\mathcal{C}^A$.
We then change the weights $\phi$ of the scorer until the selection differs, which gives a second context $\mathcal{C}^B$ of the same size in which one segment of $\mathcal{C}^A$ is swapped for another candidate; the adjacent segment stays in both.
The generator denoises the future of the query under each context with matched noise and denoising timesteps, and we record the two denoising losses.
Since the two contexts differ only in the swapped segment, the gap between the losses shows which of the two segments serves this prediction better.

In the second stage, we update $\phi$ on the recorded comparisons so that the context with the lower loss receives the higher score (Appendix~\ref{sec:supp-selector}).
The new scorer is then kept frozen during the next generator-training stage, and the cycle repeats as further comparisons accumulate.
The target future enters selection only through these training losses; at deployment, the scorer reads the query and the bank alone.

\paragraph{Adapting from accumulated experience.}
Deployment uses the same query--retrieve--predict interface, with both the scorer and generator frozen.
Episodes recorded during actual robot rollouts add interactions to the bank and make new grounding evidence available for subsequent queries.
Given informative experience from an unfamiliar setup, the model can adapt its predictions to that setup without a dedicated calibration sequence.
For control, different candidate action sequences can each query the bank for relevant evidence before their predicted visual outcomes inform policy action selection.

\subsection{Training Data}
\label{sec:method-data}

We train on aligned video--action interactions spanning diverse scenes and camera configurations.
Simulated demonstrations from RLBench~\cite{james2020rlbench}, RoboCasa~\cite{nasiriany2024robocasa}, and RoboMimic~\cite{mandlekar2021robomimic} are replayed with randomized cameras.
Demonstrations contain almost only successful executions, so we add perturbed and counterfactual rollouts whose outcomes include failures, countering the bias toward predicting success.
Real-world episodes from DROID~\cite{khazatsky2024droid} add visual and motion diversity.
Each training sample is cut from these recordings: one segment is the query to predict, and segments observed before it, from the same episode or from other episodes of the same setup, form its grounding context.
The bimanual model is trained on recordings generated with RoboTwin~2.0~\cite{chen2025robotwin2} (Appendix~\ref{sec:supp-bimanual-model}).

\section{Experiments}
\label{sec:experiments}

We conduct experiments to evaluate DejaWorld as an action-conditioned world model that adapts to unseen setups
from recorded interaction experience alone, with fixed generator parameters and no dedicated calibration sequence.
First, we assess its video prediction quality in unseen setups on single-arm and bimanual robots against
baselines.
Second, we test whether prediction quality improves as the experience bank grows.
Third, we compare heuristic and learned context selection.
Fourth, we build an agentic framework in which a GPT-based vision-language policy previews its plans with
DejaWorld before it acts, and measure how much these previews help the policy.

\subsection{Experiment Setups}
\label{sec:exp-setup}

\paragraph{Evaluation settings.}
We evaluate on environments that are \emph{unseen during training}: simulated and real-world single-arm episodes
from LIBERO-Pro2.0~\cite{zhou2026liberopro2} and AnchorZ~\cite{anchorz2026franka}, and bimanual episodes from
RoboDojo-Sim and RoboDojo-Real~\cite{chen2026robodojo}, with 1,485 evaluation queries in total.
We deliberately place the queries at interaction events such as grasps and releases, where a world model is
hardest to get right (Appendix~\ref{sec:supp-protocol}).
For each query, the model predicts two consecutive future action sequences of $H = 16$ steps each.

\paragraph{Training details.}
During training, the model predicts 16 future frames, each showing three camera views at $512 \times 384$
resolution.
It is conditioned on the anchor frame, a future action chunk of 16 steps, and a context of up to eight segments.
The model is trained on $4 \times 8$ NVIDIA H100 or B200 GPUs with a total batch size of 32, and training takes
about two days.
Appendix~\ref{sec:supp-impl} gives the full settings.

\subsection{World Model Quality Analysis}
\label{sec:exp-main}

\paragraph{Baselines and metrics.}
We compare DejaWorld against two baselines evaluated on the same queries.
\emph{SyncWorld}~\cite{yang2026syncworld} grounds actions through visual calibration: besides its recent history,
SyncWorld w/ calib.\ receives a calibration episode recorded in the evaluation setup, and SyncWorld w/o calib.\ does
not.
\emph{Recent-8} is trained from the same initialization and data as DejaWorld, but always reads the eight most
recent segments of the current episode.
We also report \emph{DejaWorld w/ fixed weights}, a variant of our method that retrieves from the same experience
bank but ranks the candidates with fixed, equal weights in place of the learned selector.
Recent-8 and both DejaWorld variants read a context of $K = 8$ segments.
We report PSNR~\cite{hore2010psnr}, SSIM~\cite{wang2004ssim}, and LPIPS~\cite{zhang2018lpips}, computed between the
predicted and ground-truth frames over the anchor frame and both rounds and averaged over the three cameras.

\begin{figure*}[t]
  \centering
    \includegraphics[width=\textwidth]{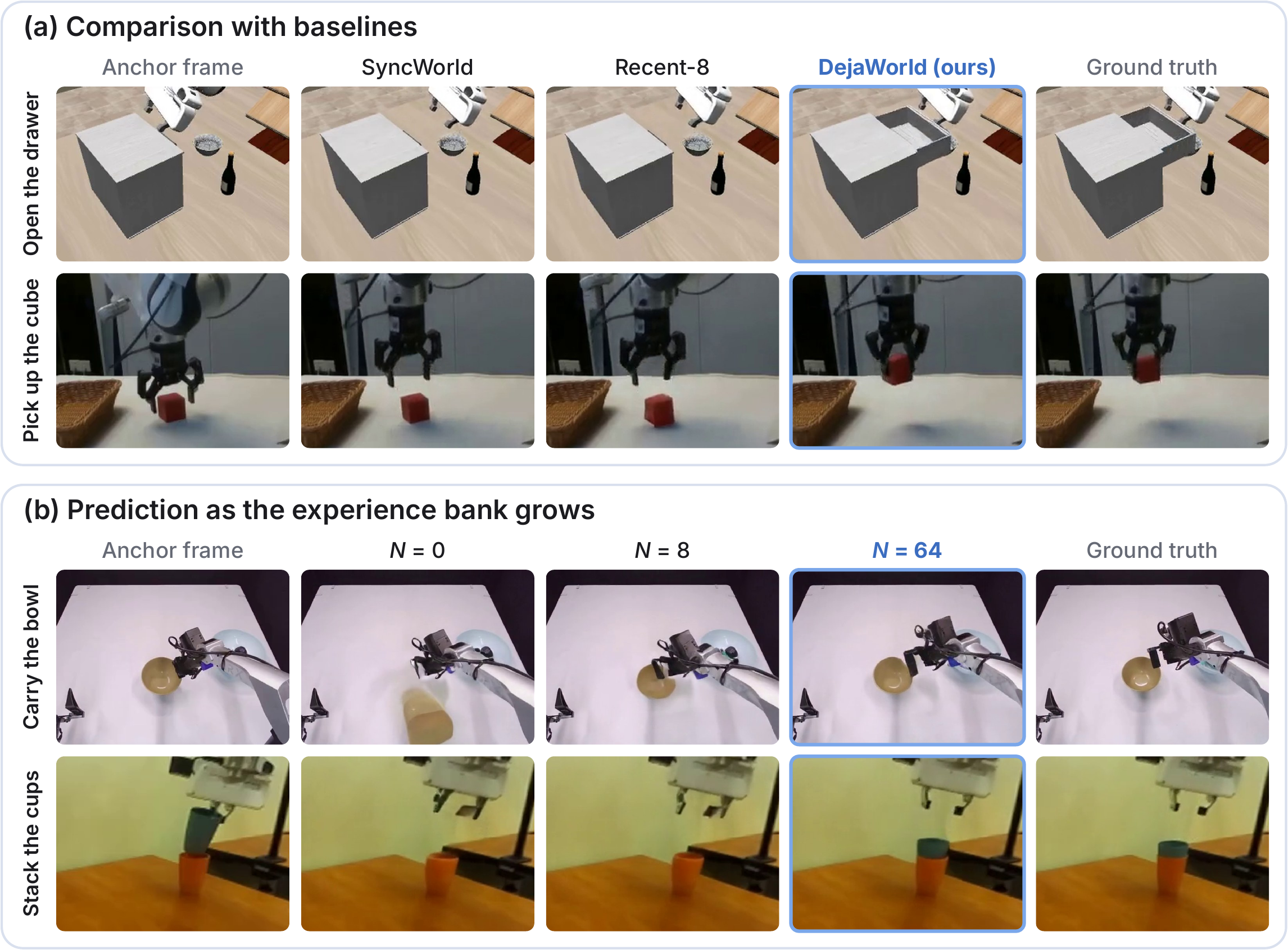}
  \caption{Qualitative results. Each row shows one query in one camera view: its anchor frame, the last frame of
    each prediction, and the ground truth.
    (a)~All models start from the same anchor frame and receive the same actions. Opening a drawer, SyncWorld and
    Recent-8 move the gripper but leave the drawer shut, while DejaWorld opens it. Picking up a cube, both baselines
    leave the cube on the table, while DejaWorld lifts it, as in the ground truth. SyncWorld runs with a calibration
    episode where the setup provides one.
    (b)~Predictions of DejaWorld with $N$ other episodes in the experience bank; parameters and the context of
    $K = 8$ segments are the same in every image. With $N = 0$, the bowl carried by a bimanual robot turns into a
    block and the cup being stacked vanishes; with $N = 64$, both predictions match the ground truth.}
    \label{fig:qual}
\end{figure*}

\paragraph{Results and generalization.}
According to \cref{tab:main}, the two DejaWorld variants attain the best results on all evaluation sets and metrics.
Unlike calibration-based grounding, DejaWorld requires only the interactions that a setup has already recorded: it
applies to AnchorZ, which provides no calibration episode, whereas SyncWorld w/ calib.\ cannot be evaluated there
(shown as --).
DejaWorld is also more accurate than the calibration-based SyncWorld, with or without a calibration episode.
Interactions retrieved from the experience bank also ground a prediction better than the most recent history:
DejaWorld improves over Recent-8 on single-arm and bimanual robots, by up to 2.60\,dB in PSNR on the real-robot set
AnchorZ.
The learned selector (\cref{sec:exp-selector}) adds a further PSNR gain over DejaWorld w/ fixed weights on every
set.
\Cref{fig:qual}(a) shows two queries in which DejaWorld predicts the outcome of the contact.
These results indicate that DejaWorld is more general than a fixed recent history and calibration-based grounding,
and more accurate where they apply.

\begin{table}[htbp]
  \centering
  \footnotesize
  \setlength{\tabcolsep}{0.5pt}
  \def\mainpanelwidth{0.75\linewidth}    \def\calibrow{29.11 & 0.911 & 0.042}  (a) Single-arm robots\\[2pt]
  \begin{tabular*}{\mainpanelwidth}{@{\extracolsep{\fill}} l ccc ccc @{}}
    \toprule
    \textbf{Method} & \multicolumn{3}{c}{\textbf{LIBERO-Pro2.0}} & \multicolumn{3}{c}{\textbf{AnchorZ}} \\
    \cmidrule(lr){2-4} \cmidrule(lr){5-7}
    & PSNR$\uparrow$ & SSIM$\uparrow$ & LPIPS$\downarrow$
    & PSNR$\uparrow$ & SSIM$\uparrow$ & LPIPS$\downarrow$ \\
    \midrule
    \textbf{SyncWorld w/o calib.} & 28.87 & 0.907 & 0.047 & 25.31 & 0.871 & 0.118 \\
    \textbf{SyncWorld w/ calib.} & \calibrow & -- & -- & -- \\
    \textbf{Recent-8} & 28.82 & 0.913 & 0.046 & 24.35 & 0.862 & 0.135 \\
    \midrule
    \textbf{DejaWorld w/ fixed weights} & 29.48 & 0.916 & 0.038 & 26.09 & 0.879 & 0.103 \\
    \textbf{DejaWorld (ours)} & \textbf{30.59} & \textbf{0.928} & \textbf{0.032} & \textbf{26.95} & \textbf{0.889} & \textbf{0.089} \\
    \bottomrule
  \end{tabular*}\\[5pt]
  (b) Bimanual robots\\[2pt]
  \begin{tabular*}{\mainpanelwidth}{@{\extracolsep{\fill}} l ccc ccc @{}}
    \toprule
    \textbf{Method} & \multicolumn{3}{c}{\textbf{RoboDojo-Sim}} & \multicolumn{3}{c}{\textbf{RoboDojo-Real}} \\
    \cmidrule(lr){2-4} \cmidrule(lr){5-7}
    & PSNR$\uparrow$ & SSIM$\uparrow$ & LPIPS$\downarrow$
    & PSNR$\uparrow$ & SSIM$\uparrow$ & LPIPS$\downarrow$ \\
    \midrule
    \textbf{Recent-8} & 27.82 & 0.861 & 0.129 & 22.65 & 0.851 & 0.182 \\
    \midrule
    \textbf{DejaWorld w/ fixed weights} & 29.32 & \textbf{0.879} & \textbf{0.095} & 23.52 & 0.864 & 0.148 \\
    \textbf{DejaWorld (ours)} & \textbf{29.83} & 0.878 & 0.099 & \textbf{23.80} & \textbf{0.869} & \textbf{0.145} \\
    \bottomrule
  \end{tabular*}
  \caption{\textbf{Comparison of video quality across simulation and real-world domains.} Each model predicts two
    consecutive rounds of 16 steps from an anchor frame, and the metrics are averaged over both rounds and over the three cameras of each set.
    (a)~Unseen single-arm setups, recorded with two third-person cameras and a wrist camera: LIBERO-Pro2.0 is
    simulated, and AnchorZ is a public dataset of a real Franka arm.
    (b)~The bimanual RoboDojo robot in simulation and on the real robot, recorded with a head camera and two wrist
    cameras.
    Recent-8 and both DejaWorld variants read a context of $K = 8$ segments: Recent-8 always reads the eight most
    recent segments of the current episode, while DejaWorld w/ fixed weights retrieves from the same experience
    bank as DejaWorld but ranks the candidates with fixed, equal weights. Best in bold.}
  \label{tab:main}
\end{table}

\begin{table*}[t]
  \centering
  \footnotesize
  \setlength{\tabcolsep}{4pt}
  \begin{tabular}{c ccc ccc ccc}
    \toprule
    & \multicolumn{3}{c}{LIBERO-Pro2.0} & \multicolumn{3}{c}{ManiSkill} & \multicolumn{3}{c}{AnchorZ} \\
    \cmidrule(lr){2-4} \cmidrule(lr){5-7} \cmidrule(lr){8-10}
    Bank size $N$
    & PSNR$\uparrow$ & SSIM$\uparrow$ & LPIPS$\downarrow$
    & PSNR$\uparrow$ & SSIM$\uparrow$ & LPIPS$\downarrow$
    & PSNR$\uparrow$ & SSIM$\uparrow$ & LPIPS$\downarrow$ \\
    \midrule
    0 & 28.90 & 0.913 & 0.044 & 25.56 & 0.803 & 0.068 & 24.98 & 0.862 & 0.132 \\
    4 & 29.64 & 0.921 & 0.038 & 26.09 & 0.811 & 0.060 & 25.18 & 0.865 & 0.130 \\
    8 & 29.71 & 0.921 & 0.038 & 26.20 & 0.812 & 0.058 & 25.42 & 0.867 & 0.125 \\
    16 & 29.99 & 0.925 & 0.036 & 26.31 & 0.813 & 0.057 & 26.09 & 0.877 & 0.107 \\
    32 & 30.13 & 0.925 & 0.035 & 26.45 & 0.815 & 0.055 & 26.46 & 0.882 & 0.101 \\
    64 & \textbf{30.23} & \textbf{0.926} & \textbf{0.034} & \textbf{26.50} & \textbf{0.816} & \textbf{0.054} & \textbf{26.64} & \textbf{0.883} & \textbf{0.099} \\
    \bottomrule
  \end{tabular}
  \caption{\textbf{Test-time scaling.} DejaWorld uses the same parameters and a context of $K = 8$ segments in every
    row; only the number $N$ of other episodes in the experience bank changes, and each larger bank contains every
    smaller one. With $N = 0$, the bank holds only the observed prefix of the query's own episode. Metrics are
    averaged over the three cameras, on 88, 90, and 73 queries of the three datasets. Best in bold.}
  \label{tab:scaling}
\end{table*}

\subsection{Scaling with Experience}
\label{sec:exp-scaling}

\begin{figure}[t]
  \centering
  \includegraphics[width=\linewidth]{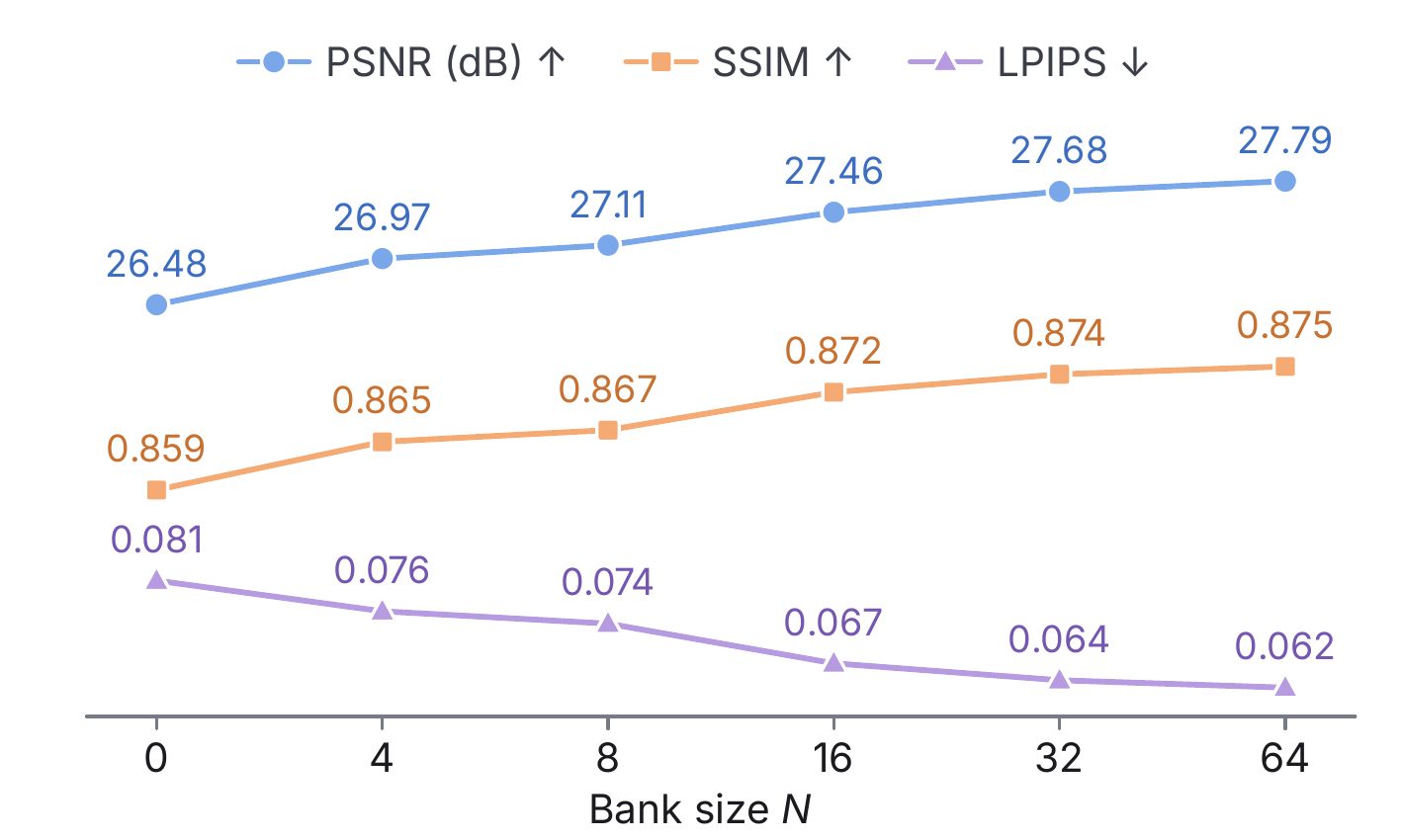}
  \caption{Prediction quality of DejaWorld against the number $N$ of other episodes in the experience bank, averaged
    over the three datasets. Each metric is drawn on its own vertical scale with its values at the points: PSNR and
    SSIM rise and LPIPS falls as the bank grows. The parameters and the context of $K = 8$ segments are the same at
    every point; \cref{tab:scaling} lists the values per dataset.}
  \label{fig:scaling}
\end{figure}

We measure how prediction improves as the size of the experience bank grows, while the model and its context budget
stay fixed.
We evaluate on 88 queries from LIBERO-Pro2.0, 90 from ManiSkill~\cite{tao2025maniskill3}, and 73 from AnchorZ.
For each query, the experience bank holds the observed prefix of its own episode and $N$ other episodes recorded in
the same setup, with $N \in \{0, 4, 8, 16, 32, 64\}$, so a larger bank contains every smaller one.
No bank episode contains a query, and the episodes are added in one fixed random order.
We use the same model, context budget of $K = 8$ segments, and two-round evaluation as in \cref{sec:exp-setup}; the
context is selected again before the second round.

\paragraph{Results.}
\Cref{tab:scaling} reports the results, and \cref{fig:scaling} plots each metric, averaged over the three
datasets, against the size of the bank.
Prediction improves with every increase of the bank on all three datasets.
From the episode's own prefix to a bank of 64 episodes, PSNR rises from 28.90\,dB to 30.23\,dB on LIBERO-Pro2.0, from
25.56\,dB to 26.50\,dB on ManiSkill, and from 24.98\,dB to 26.64\,dB on AnchorZ.
\Cref{fig:qual}(b) shows two real-robot queries, where a larger bank changes the predicted outcome of the
interaction, not only the sharpness of the frame.
The context changes with the bank.
Of the seven retrieved segments, the number that comes from other episodes rises from none to 5.5, 3.2, and 6.4 on
average, as the bank comes to offer interactions more relevant to the query than its own prefix.
Every row uses the same parameters and the same context budget, so the gains come from a larger pool of evidence to
select from, not from a longer input or further training.
Appendix~\ref{sec:supp-composition} varies the content of the bank at a fixed size: most of the gain comes from
episodes that show the task of the query, and a bank recorded in another setup leaves the prediction unchanged.

\subsection{Learned Context Selection}
\label{sec:exp-selector}

\begin{figure}[t]
  \centering
    \includegraphics[width=\linewidth]{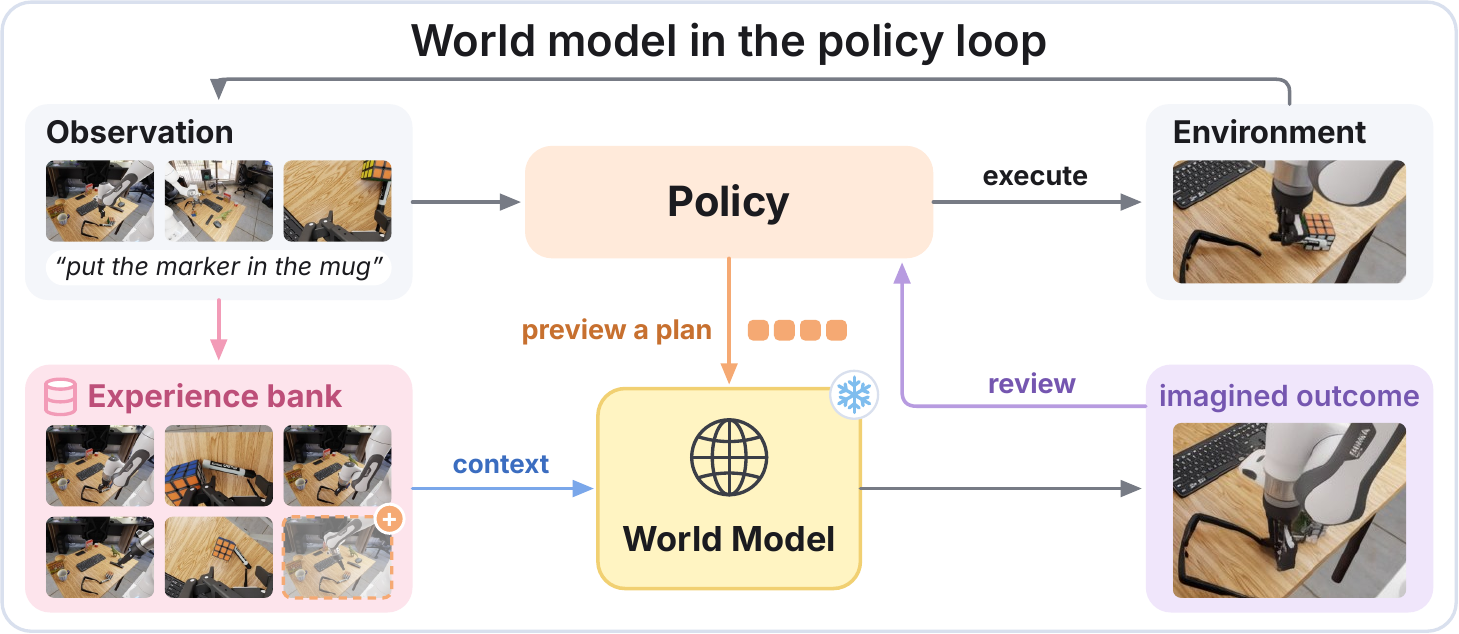}
    \caption{World model in the policy loop.
    The policy sends a plan to the world model, which predicts its outcome with context read from the experience
    bank. The policy reviews the imagined outcome and revises or executes the plan, one plan at a time and at most
    three per decision. Each observation is recorded into the bank. The policy asks for a preview only when it is
    highly uncertain about a plan; otherwise it executes the plan without one.}
  \label{fig:policy}
  \vspace{-6mm}
\end{figure}

Since the context budget is fixed, the generator sees only a small part of the experience bank, and the quality of
its prediction depends on which segments are selected.
We compare the learned selector of DejaWorld with DejaWorld w/ fixed weights, the variant of
\cref{sec:exp-main}.
Both read the same experience bank, apply the same exclusions, and reserve the same segments before ranking
(\cref{sec:method-context}); they differ in how they rank the candidates for the remaining slots.
The variant with fixed weights ranks by a hand-designed heuristic that adds the seven similarity cues of
\cref{sec:method-selector} with equal weights.
DejaWorld instead learns the weights of the scorer in \cref{eq:context-score} from the generator itself, by comparing
its denoising loss under two contexts that differ in one segment (\cref{sec:method-training}).
Each generator is trained on the contexts that its own selection produces.
We evaluate on the queries of \cref{sec:exp-main} and on 100 ManiSkill queries selected by the same rule, with a
budget of $K = 8$ segments, including the segment adjacent to the anchor, and report PSNR.

\begin{table}[htbp]
  \centering
  \footnotesize
  \setlength{\tabcolsep}{6pt}
  \begin{tabular}{l ccc}
    \toprule
    Preview & 70 episodes & 55 episodes & 25 episodes \\
    \midrule
    None (policy only) & 43 & 40 & 36 \\
    Recent-8 & 44 & 42 & 36 \\
    DejaWorld w/ fixed weights & 50 & 51 & 56 \\
    DejaWorld (ours) & 51 & 49 & 48 \\
    \midrule
    Simulator (oracle) & 84 & 84 & 84 \\
    \bottomrule
  \end{tabular}
  \caption{World model in the policy loop on LIBERO (14 task instances, five initial states each). Before it acts,
    the policy can preview up to three plans per decision with the given source; without a preview, it acts on its
    observations alone. We report the task success rate
    (\%) on all 70 episodes and on subsets of 55 and 25 episodes, with twice the standard step limit of each task.
    The simulator preview executes a plan in the simulator and restores the scene, so it shows the true outcome of
    the plan and serves as an oracle.}
  \label{tab:policy}
\end{table}

\paragraph{Results.}
The learned selector improves PSNR over DejaWorld w/ fixed weights by 1.11\,dB on LIBERO-Pro2.0, 0.53\,dB on
ManiSkill, and 0.86\,dB on AnchorZ.
The gain holds on each camera, between 1.08 and 1.13\,dB on LIBERO-Pro2.0 and between 0.79 and 0.99\,dB on AnchorZ
(Appendix~\ref{sec:supp-camera}).
The two selectors fill the same slots with different evidence: they agree on only a few of the segments selected
besides the adjacent one, and the learned selector keeps more of them from the current episode.
The segments most similar to a query are thus not always the ones the generator predicts best from, and a ranking
fitted to the generator's own loss makes better use of a fixed budget.

\subsection{World Model for Policy}
\label{sec:exp-policy}

\paragraph{World model as a tool.}
A general-purpose vision-language model can propose robot motions from images, but it is unreliable at foreseeing how
the scene will change under them and at relating a numerical action to its effect in the camera views.
We therefore give such a policy DejaWorld as a tool that previews its plans (\cref{fig:policy}).
The policy is OpenAI GPT-6.1 Sol, a vision-language model without robot-specific training.
At each decision, it observes the camera images and the end-effector pose and writes a plan, a short sequence of
end-effector motions and gripper commands.
When it is uncertain about the outcome, typically at contact events such as grasping and releasing, it asks for a
preview: DejaWorld predicts the video of the plan from the current observation while the robot stays still, and the
policy then executes the plan or revises it, with at most three previews per decision.
Every executed step is recorded into the experience bank, so later previews draw on the policy's own interactions.

\paragraph{Setup.}
We run the loop on 14 task instances of LIBERO~\cite{liu2023libero}, each from five initial states, and vary only the
source of the preview.
Without a preview, the policy acts on its observations alone.
Recent-8, DejaWorld w/ fixed weights, and DejaWorld preview a plan as world models.
The simulator preview executes the plan in the simulator and restores the scene; it shows the true outcome and bounds
the benefit of a preview.
All preview sources are evaluated on the same 70 episodes.
We report task success rates on the full set and on subsets of 55 and 25 episodes, using twice the standard step
limit of each task.

\paragraph{Results.}
According to \cref{tab:policy}, the policy succeeds far more often when the simulator shows it the true outcome of a
plan than when it acts alone, so what it lacks most is foresight of how its actions change the scene.
Previewing plans with a world model supplies part of this foresight without a simulator: with DejaWorld, the policy
succeeds more often than it does alone.
Meanwhile, Recent-8, the least accurate world model in \cref{tab:main}, leaves the policy close to where it is alone,
while both DejaWorld variants, which ground their predictions in the experience bank, raise its success rate.
These results indicate that a world model helps a general-purpose policy on manipulation tasks, and that gains in
prediction quality carry over to downstream task success.

\section{Conclusion}
\label{sec:conclusion}

We presented DejaWorld, a framework for in-context dynamics grounding in action-conditioned video world models.
By learning to use historical video--action interactions as evidence, the model grounds future predictions in the action--visual relations of a particular setup.
At deployment, accumulated experience expands the available evidence while the generator's parameters remain fixed.
Our held-out prediction study shows improving video quality with larger experience banks.
On unseen single-arm and bimanual setups, DejaWorld predicts more accurately than a fixed recent history, and it
applies where no calibration episode is available.
A selector fitted to the generator's own loss{} makes better use of a fixed context budget than a hand-designed
similarity ranking.
As a preview tool, DejaWorld raises the task success rate of a general-purpose vision-language policy on LIBERO from
43\% to 51\%.

{
    \small
    \bibliographystyle{ieeenat_fullname}
    \bibliography{main}
}

\clearpage
\appendix

\providecommand{\fixedsel}{DejaWorld w/ fixed weights}
\providecommand{\fixedselmid}{DejaWorld w/ fixed weights}

\section{Appendix Overview}
\label{sec:supp-overview}

This appendix provides additional implementation details, evaluation protocols, additional analysis, and qualitative
results that complement the main paper.
It is organized as follows.

\begin{itemize}[leftmargin=2.5em, itemsep=3pt, topsep=6pt]
  \item \cref{sec:supp-impl} presents additional training details, including the model and training configuration,
    the construction of the context, and the training data.
  \item \cref{sec:supp-protocol} details the evaluation protocol, including the inference configuration, the
    baselines, and the evaluation sets.
  \item \cref{sec:supp-analysis} analyzes the performance of DejaWorld from six complementary angles: its
    inference cost, its accuracy over longer rollouts, the physical correctness of its predictions, the
    experience in the bank that its gains come from, the order in which the bank is filled, and its accuracy on
    each camera.
  \item \cref{sec:supp-failure} presents representative failure cases and their qualitative analysis.
  \item \cref{sec:supp-qual} provides additional qualitative results.
\end{itemize}

\section{Training Details}
\label{sec:supp-impl}

\subsection{Setting Details}
\label{sec:supp-model}

\subsubsection{Model and Training Configuration}

Our model is built on top of the \texttt{nvidia/Cosmos3-Nano} checkpoint and follows the
Cosmos~3~\cite{nvidia2026cosmos3} latent video flow-matching formulation.
The backbone uses the Wan2.2 high-compression VAE~\cite{wan2025}, which applies a $4 \times 16 \times 16$
spatio-temporal compression ratio, with an additional $2 \times 2$ patchification stage.
On top of the pretrained transformer, we add a learned temporal tag to the tokens of each context segment: it encodes
the distance between the segment and the anchor within the current episode, and one shared value marks the segments
of other episodes.
We fine-tune the generation expert of the backbone, its timestep embedding, the input and output projections of the
video and action tokens, and the temporal tags; all other parameters are frozen.

Each training sample contains up to eight context segments and one query, which holds the anchor frame, 16 actions,
and the 16 future frames to predict.
Each frame is a strip of $1536 \times 384$ pixels that concatenates the views of three cameras side by side, at
$512 \times 384$ pixels each: two third-person cameras and the wrist camera of a single-arm robot, or the head
camera and the two wrist cameras of a bimanual robot.
Context segments enter before the query as clean video tokens with their aligned actions; only the frames of the
query are noised and scored by the flow-matching loss.
The adjacent segment $\tau_t$ covers the 16 steps that end at the anchor.
A retrieved segment covers 32 steps with a temporal stride of 2, so at the token cost of 16 steps it shows the
matched motion together with what led up to it.
\Cref{tab:supp-config} lists the core training settings; the model is trained on $4 \times 8$ NVIDIA H100 or B200 GPUs
with one sample per GPU, and training takes about two days.

\begin{table}[h]
  \centering
  \footnotesize
  \setlength{\tabcolsep}{6pt}
  \begin{tabular}{l l}
    \toprule
    Setting & Value \\
    \midrule
    Resolution & $1536 \times 384$ (three views of $512 \times 384$) \\
    Predicted frames & 16 \\
    Context segments $K$ & uniform in $\{1, \ldots, 8\}$ \\
    Training steps & 88k \\
    GPUs & 32 \\
    Batch size & 32 \\
    Optimizer & AdamW, weight decay 0.05 \\
    Learning rate & $5 \times 10^{-5}$ \\
    Precision & \texttt{bf16} \\
    \bottomrule
  \end{tabular}
  \caption{Core training settings of the single-arm model.}
  \label{tab:supp-config}
\end{table}

\subsubsection{Augmentation}
\label{sec:supp-augmentation}

Every training sample draws its own action convention and applies it to the query and to all segments of its context
alike, so that actions and video stay consistent within a sample while the convention changes from sample to sample.
Let the end-effector pose at step $t$ be the homogeneous transform
\begin{equation}
  \mathbf{T}_t =
  \begin{bmatrix} \mathbf{R}_t & \mathbf{p}_t \\ \mathbf{0}^{\top} & 1 \end{bmatrix} \in SE(3).
\end{equation}
For each sample, we draw an axis transform $\mathbf{S} \in \mathbb{R}^{3 \times 3}$ and a scale $s$, and transform
every pose of the sample by
\begin{equation}
  \mathbf{R}'_t = \mathbf{R}_t \mathbf{S}, \qquad \mathbf{p}'_t = s\,\mathbf{p}_t ,
\end{equation}
where $\mathbf{S}$ is drawn uniformly from the 24 signed permutation matrices with $\det(\mathbf{S}) = +1$, which
permute the axes of the end-effector frame and flip their signs while keeping the frame right-handed, and
$s \sim \mathcal{U}(0.7, 1.5)$.
An action is the motion between two consecutive poses, $\mathbf{T}_t^{-1} \mathbf{T}_{t+1}$, so its rotation
$\Delta\mathbf{R}$ becomes $\mathbf{S}^{\top} \Delta\mathbf{R}\, \mathbf{S}$ and its translation
$\Delta\mathbf{p}$ becomes $s\, \mathbf{S}^{\top} \Delta\mathbf{p}$, while the video is unchanged.
A numerical action therefore has no fixed meaning across samples, and the model can only resolve it from the
video--action pairs in the context.

The views are varied in the same way for the query and its context: the two third-person cameras take their cells
in a random order, and one of the three cells is hidden with probability 0.1 and two with probability 0.05.

\subsubsection{Alternating Training}
\label{sec:supp-training}

The generator and the learned selector are trained in alternation.
Labelling iterations compare contexts under the frozen generator and do not update it; the scorer is updated after
each block of them, and the generator then trains on the contexts it selects (\cref{sec:supp-selector}).

\subsubsection{Bimanual Model}
\label{sec:supp-bimanual-model}

The bimanual model starts from the same initialization as the single-arm model, with the bimanual action layers
initialized from the single-arm ones.
It is trained on recordings generated with RoboTwin~2.0~\cite{chen2025robotwin2}: 45,184 demonstrations of 50 tasks
on four bimanual embodiments and 179,817 counterfactual rollouts, each with a head camera and two wrist cameras.
The generator and the selector alternate in the same way.
The action, pose, and wrist terms of the selector are computed for each arm and combined by their root mean square
over the two arms.

\subsection{Experience Bank and Context Construction}
\label{sec:supp-bank-impl}

The bank indexes one candidate segment at every fourth frame of every recording.
For each candidate, it stores the end-effector trajectory relative to its first frame, the gripper states, the
starting pose, and the DINOv2~\cite{oquab2024dinov2} feature of each camera cell at its first frame.
Trajectories and poses are expressed in the frame of the third-person camera, so they can be compared between
recordings without a common world frame.

Earlier segments of the current episode are always candidates.
A segment of another episode is a candidate only if both of its third-person cameras lie within $10^\circ$ of
rotation and 10\,cm of position of the cameras of the query, which is the working definition of the same setup, and
if its gripper starts within $40^\circ$ of the approach direction of the query.

The context is built as described in \cref{sec:method-context}.
After the adjacent segment, up to $\min(2, K - 2)$ slots are reserved for earlier segments of the current episode in
which the wrist camera observed the region that the proposed actions move the gripper into, when the adjacent segment
does not show this region.
The remaining slots are filled in the order of the scorer $r_\phi$ over all admitted candidates, so segments of the
current episode and of other episodes compete for the same slots.
A context can hold fewer than $K$ segments when the bank offers fewer.

\subsection{Learning Context Relevance}
\label{sec:supp-selector}

The scorer $r_\phi$ is linear in the query--segment descriptor, which is standardized with the statistics of the
compared contexts.
The descriptor holds seven similarity terms, each measured relative to the other candidates of the query (the action
distance on four consecutive parts of the proposed sequence, the starting pose, the third-person appearance, and the
wrist appearance), together with the temporal proximity of the segment, the relationship of its recording to that of
the query, and its initial retrieval ranks.

The scorer learns from the denoising loss of the frozen generator under two contexts of one query.
For the $n$-th labelled query $\mathcal{Q}_n$, the current scorer composes the context $A_n$ as in
\cref{sec:supp-bank-impl}.
A second context $B_n$ is composed in the same way after one weight of $\phi$ is scaled by the smallest factor that
changes the selection, so that $B_n$ holds one segment that $A_n$ does not and both hold the adjacent segment.
Let $L_n(C)$ denote the unweighted flow-matching loss of the generator's denoising prediction under the context $C$,
with the same noise and timestep for both contexts.
The preference of the generator for $B_n$ is
\begin{equation}
  p_n=\sigma\!\left(-\frac{\log L_n(B_n)-\log L_n(A_n)}{T}\right),
  \label{eq:context-preference}
\end{equation}
where $\sigma$ is the logistic function and $T$ a temperature.
The score of a context is the sum of the scores of its segments,
$S_\phi(C)=\sum_{\tau_i\in C}r_\phi(\mathcal{Q}_n,\tau_i)$, so the difference $S_\phi(B_n)-S_\phi(A_n)$ depends only
on the two swapped segments.
With $\hat p_n=\sigma\big(S_\phi(B_n)-S_\phi(A_n)\big)$, the scorer minimizes
\begin{equation}
  \begin{aligned}
    \mathcal L_{\mathrm{sel}}
    &= -\sum_{n}\big[p_n\log\hat p_n+(1-p_n)\log(1-\hat p_n)\big] \\
    &\quad + \frac{\lambda}{2}\|\phi\|_2^2 .
  \end{aligned}
  \label{eq:selector-ranking}
\end{equation}
The compared pairs accumulate across the labelling blocks, and each update of the scorer uses all of them.

\subsection{Training Data}
\label{sec:supp-data}

\Cref{tab:supp-data} lists the recordings of the single-arm model.
Of the 455,580 simulated recordings, 38,400 are demonstrations rendered under several camera sets; the others are
perturbed or counterfactual rollouts, which depart from a demonstration as described below.
A training sample draws its source by the shares of \cref{tab:supp-data}, then a recording and an anchor.

\begin{table}[h]
  \centering
  \footnotesize
  \setlength{\tabcolsep}{3pt}
  \begin{tabular}{l l r r}
    \toprule
    Source & Content & Recordings & Queries \\
    \midrule
    DROID~\cite{khazatsky2024droid} & real teleoperation & 68,768 & 42.0\% \\
    RLBench~\cite{james2020rlbench} & demos, perturbed & 32,423 & 10.0\% \\
    RoboCasa~\cite{nasiriany2024robocasa} & demos, counterfactual & 50,543 & 7.5\% \\
    RoboMimic~\cite{mandlekar2021robomimic} & demos, counterfactual & 108,755 & 11.7\% \\
    RoboCasa, generated & counterfactual & 119,385 & 15.6\% \\
    RoboMimic, generated & counterfactual & 144,474 & 13.2\% \\
    \midrule
    Total & & 524,348 & 100\% \\
    \bottomrule
  \end{tabular}
  \caption{Training data of the single-arm model during alternating training. ``Queries'' is the share of training
    queries drawn from a source; every recording is in the bank.}
  \label{tab:supp-data}
\end{table}

\paragraph{Counterfactual rollouts.}
Let $(a^{\star}_{1}, \ldots, a^{\star}_{L})$ be the actions of a demonstration.
We first replay them and record the result as the reference, and then generate further rollouts in one of two modes.
The default mode, drawn with high probability, is a scripted divergence: a breakpoint $p$ is drawn uniformly from
$\{0, \ldots, L - 1\}$, the actions up to $p$ are kept, and the rest is replaced by synthetic motion,
\begin{equation}
  a^{\mathrm{cf}}_{\tau} =
  \begin{cases}
    a^{\star}_{\tau}, & \tau \le p, \\
    \tilde{a}_{\tau}, & \tau > p,
  \end{cases}
  \qquad \tau = 1, \ldots, L,
\end{equation}
where $(\tilde{a}_{p+1}, \ldots, \tilde{a}_{L})$ consists of one or two segments of constant motion, each either a
large displacement along one control axis or a coordinated motion along several.
The other mode is a noisy replay, which keeps the whole demonstration and perturbs it,
\begin{equation}
  a^{\mathrm{cf}}_{\tau} = a^{\star}_{\tau} + \varepsilon_{\tau}, \qquad \tau = 1, \ldots, L,
\end{equation}
where $\varepsilon_{\tau}$ is nonzero only around sparse control points: 4\% of the steps are selected as
non-overlapping control points with an interval of 24 steps, each receives Gaussian noise with a standard deviation
of 0.2, and the noise is interpolated linearly over a local window.
The two sets marked ``generated'' in \cref{tab:supp-data} hold only counterfactual rollouts, generated from RoboCasa
and RoboMimic demonstrations in groups that each have their own camera rig.

\section{Evaluation Details}
\label{sec:supp-protocol}

\subsection{Inference Configuration}
\label{sec:supp-eval}

All models generate with 20 sampling steps, without classifier-free guidance, and with a fixed seed.
The second round of a query starts from the last generated frame of the first.
For the models that retrieve, the context is built again at this frame: the generated frames of the first round form
the adjacent segment, and the appearance terms are computed on the generated frame.
In the single-arm sets, every episode has one fixed action convention that differs from the convention of the
recorded data, and it applies to the queries of the episode and to every segment retrieved for them.
PSNR, SSIM, and LPIPS are computed for each camera on its cell of $512 \times 384$ pixels over the 33 frames of a
query, and are averaged over the three cameras and then over the queries.

\subsection{Baselines}
\label{sec:supp-baselines}

\emph{Recent-8} has the architecture of DejaWorld without the temporal tags.
Its context holds the $K$ most recent segments of the current episode, read at every frame, with $K$ drawn uniformly
from 1 to 8 in training and $K = 8$ in evaluation.
It is trained from the same initialization and data as DejaWorld, and it takes no alternating training.
The bimanual Recent-8 continues from this model on the RoboTwin~2.0 recordings.

\emph{\fixedsel} shares the architecture, the candidates, the admission rule, and the reserved
slots of DejaWorld, and ranks the candidates by the sum of the seven similarity terms with weight 1.
The bimanual model with fixed weights starts from the same model as the bimanual DejaWorld.

\emph{SyncWorld}~\cite{yang2026syncworld} is evaluated in its three-camera form, which predicts the same strip of
three cells.
Besides the anchor frame and the actions, it receives up to 25 frames of the current episode at every third frame.
SyncWorld w/ calib.\ also receives the calibration clip of the setup.

\subsection{Evaluation Set Construction}
\label{sec:supp-evalset}

All evaluation sets of \cref{sec:experiments} are built by one pipeline.
It turns the episodes of a source into interaction events, the events into candidate queries, and the candidates into
the selected queries, with the same rules for simulated and real data and for single-arm and bimanual robots.

Most frames of a manipulation episode show the arm moving through free space.
The frames in which the robot interacts with an object are harder for a world model to predict, so every query is
placed at an interaction event: its anchor lies shortly before the robot grasps, releases, or pushes an object, and the event and its outcome
fall inside the predicted frames.

Three choices make the pipeline apply to every source.
First, an event is defined by what the robot does, read from the gripper signal and, where they exist, the object
states, never from pixels.
Second, the rule needs only signals that every robot logs, and a source differs only in what it adds to them: a
simulator logs the state of every object, a real robot only its own.
Third, every step is deterministic, with fixed thresholds and hashes in place of random draws.
No step reads the output of a model, and all methods are evaluated on the same queries.
\Cref{tab:supp-sets} lists the resulting sets.

\begin{table*}[t]
  \centering
  \footnotesize
  \setlength{\tabcolsep}{2.8pt}
  \setlength{\tabcolsep}{1.7pt}\begin{tabular}{l ccc ccc cccc c}
    \toprule
    & & & & \multicolumn{3}{c}{Events} & \multicolumn{4}{c}{Queries} & Episodes \\
    \cmidrule(lr){5-7} \cmidrule(lr){8-11}
    Set & Setups & Episodes & Rate & Detected & Visible & Candidates & Grasp & Release & Push & Free motion
    & with queries \\
    \midrule
    LIBERO-Pro2.0 & 20 & 640 & 20\,Hz & 1822 & 1533 & 970 & 196 & 387 & 2 & -- & 519 \\
    AnchorZ & 5 & 160 & 15\,Hz & 371 & -- & 144 & 4 & 139 & -- & 57 & 150 \\
    RoboDojo-Sim & 5 & 137 & 20.8\,Hz & 374 & 373 & 275 & 29 & 49 & 22 & -- & 76 \\
    RoboDojo-Real & 15 & 480 & 20.8\,Hz & 4754 & -- & 4176 & 300 & 300 & -- & -- & 479 \\
    ManiSkill & 5 & 180 & 20\,Hz & 389 & 127 & 127 & 49 & 50 & 1 & -- & 72 \\
    \bottomrule
  \end{tabular}
  \caption{Evaluation sets. ``Candidates'' are the events that pass the checks of \cref{sec:supp-candidates}; in
    AnchorZ, they are the events that remain after the review by eye and take an anchor. The sets hold 585, 200,
    100, 600, and 100 queries. For RoboDojo-Sim and ManiSkill, ``Setups'' counts the camera placements of the set.}
  \label{tab:supp-sets}
\end{table*}

\subsubsection{Interaction Events}
\label{sec:supp-events}

An event is the onset frame of something the robot does to an object.
We use two classes of events, split by whether the object is in the gripper.
Events are detected from the gripper signal and the simulator states, never from pixels; \cref{tab:supp-rule} lists
the thresholds.
Durations are defined in seconds and converted to frames at the rate of the source.

\begin{table}[t]
  \centering
  \footnotesize
  \setlength{\tabcolsep}{3pt}
  \begin{tabular}{l l}
    \toprule
    Quantity & Value \\
    \midrule
    \multicolumn{2}{l}{\emph{Gripper motion}} \\
    Smoothing window & 0.15\,s \\
    Rate that counts as moving & 0.08 per s \\
    Merge gap between runs & 0.75\,s \\
    Minimum total change & 0.15 \\
    Departure that marks the onset & 0.02 \\
    Gripper counts as open & $g > 0.6$ \\
    \midrule
    \multicolumn{2}{l}{\emph{Held object (simulators)}} \\
    Object between the fingers & within 3\,cm, $\leq$ 1\,s after onset \\
    Object carried & net displacement $\geq$ 5\,cm \\
    Object at gripper before release & within 10\,cm for 0.4\,s \\
    \midrule
    \multicolumn{2}{l}{\emph{Push (simulators)}} \\
    Object at rest & below 0.02\,m/s for 0.53\,s \\
    Object starts moving & above 0.05\,m/s, net $\geq$ 1\,cm in 0.4\,s \\
    Hand at the object & within 10\,cm \\
    Object pushed along & $\geq$ 5\,cm within 1\,s \\
    No gripper onset & within 1\,s \\
    Object rides along & relative position within 1\,cm \\
    \midrule
    \multicolumn{2}{l}{\emph{Anchor}} \\
    Start grid & every 4 frames \\
    Onset after the anchor & 3 to 13 frames \\
    History before the anchor & 8 segments of 16 frames \\
    Predicted frames & 32 \\
    \bottomrule
  \end{tabular}
  \caption{Thresholds of the event and anchor rules. Distances are from the tool centre to the surface of the
    object.}
  \label{tab:supp-rule}
\end{table}

\paragraph{Grasp and release.}
The gripper rule is the same for all sources.
It reads the gripper opening $g \in [0, 1]$ from which the gripper action is binarized: the measured opening on a
real robot and the gripper command in the simulators.
We smooth $g$ and find the runs in which it changes faster than a rate threshold, merging runs in the same direction
that are close in time.
A run is a gripper motion if $g$ changes by at least 0.15 in total, and its onset is the first frame at which $g$
departs from its level before the run.
A closing is a \emph{grasp} and an opening is a \emph{release} if the motion changes the binary gripper state of the
action; a release must follow a closing in the same episode.
On a bimanual robot, the rule is applied to each arm, and an event carries the arm that performs it.

The sources differ only in how they confirm that the gripper held an object.
In the simulators, a grasp requires an object between the fingers as they close, which is then carried before the
gripper next opens, and a release requires that this object is still at the closed gripper just before the opening.
A real robot tracks no object.
On AnchorZ, we review the events by eye and remove the 51 closings of the drawer task in which the fingers shut on
nothing before they push the drawer closed.
On RoboDojo-Real, the gripper rule is applied without a review.

\paragraph{Push.}
A push is defined only in the simulators.
An object that is not held and has been at rest starts moving while the tool centre is within 10\,cm of its surface,
and four conditions hold:
(i)~the object moves at least 5\,cm within 1\,s, so an object that is only nudged is not an event;
(ii)~no gripper closing or opening starts within 1\,s, which excludes objects knocked on the way to a grasp and
released objects that settle;
(iii)~the gripper holds nothing, since an object that moves while another is carried may have been hit by that object;
(iv)~no other object moves in the 0.4\,s after the start, except one that rides along, such as a bowl inside a drawer
that is being shut.
An object moved by another object, a falling object, and a contact that moves nothing are not events.
Distances are measured from the tool centre to the surface of the object, and displacements are net, so an object that
jitters next to the hand is neither carried nor pushed.
On a bimanual robot, a push belongs to the arm nearer to the object, and an object held by either arm counts as held.

\subsubsection{Candidate Queries}
\label{sec:supp-candidates}

An event becomes a candidate query if it passes three checks.

\paragraph{Visible.}
In the simulators, the object must be visible at the onset in the camera of the first cell, at $512 \times 384$
pixels.
In LIBERO-Pro2.0 and ManiSkill, it must cover at least 200 pixels of the simulator's segmentation image, with a bounding
box of at least 12 pixels in each direction, so occlusion by the arm counts.
The three ManiSkill setups of \cref{sec:exp-scaling} lower the first bound to 50 pixels, which admits the 4\,cm cubes
of its tasks.
In RoboDojo-Sim, the projected bounding box of the object must span at least 12 pixels in each direction.
The real sets log no object, so each of their events counts as visible.

\paragraph{Shown held.}
In LIBERO-Pro2.0 and ManiSkill, the collision shape of an object can be wider than its displayed shape, so the fingers
can stop short of what the image shows.
We drop a grasp or release if the displayed fingers stay more than 2\,mm from the displayed object, measured as the
median over the frames in which the object is held.

\paragraph{Anchor.}
The anchor frame $s$ lies on a grid of four frames, the onset falls 3 to 13 frames after $s$, at least eight complete
segments of 16 frames precede $s$, and the 32 predicted frames lie inside the episode.
Each event takes one anchor; among the valid ones, it is chosen by a hash of the event, so the choice is fixed and the
offsets spread over the range.
The history requirement removes events early in an episode.
In LIBERO-Pro2.0, most first grasps occur before frame 132, so its single-stage tasks contribute only their release.

\subsubsection{Experience Bank}
\label{sec:supp-bank}

The experience bank of a query holds the episodes of its setup.
A query reads its own episode only up to the anchor: the segments before the anchor are available, and the part of the
episode after the anchor is never a candidate.
In RoboDojo-Sim and the five-rig ManiSkill set, the bank holds the episodes of all camera placements, and retrieval
admits the segments recorded under camera views close to those of the query (\cref{sec:supp-bank-impl}).
In the simulated sets, no two episodes of a task in a setup repeat a motion, and the
episodes of the real sets are separate teleoperated recordings, so no episode in the bank shows the future of a query.

\section{Additional Analysis}
\label{sec:supp-analysis}

This section analyzes the performance of DejaWorld from six further angles, one per subsection.
\Cref{sec:supp-cost} concerns efficiency: the inference time of each method, and its change with the size of the
experience bank and with the context budget.
\Cref{sec:supp-long} concerns longer horizons: the accuracy of rollouts extended from two to five rounds.
\Cref{sec:supp-outcome} concerns the physical correctness of the predictions: where the manipulated object ends, and
whether a predicted grasp ends as the
real one does, with the object carried away or left behind, which image metrics do not capture.
\Cref{sec:supp-composition} concerns the source of the gains: the kind of experience in the bank that the
improvements come from.
\Cref{sec:supp-order} concerns the order of the bank: the scaling experiment under other orders of its episodes.
\Cref{sec:supp-camera} concerns the cameras: the results of the main comparison on each of the three cameras.

\subsection{Inference Cost}
\label{sec:supp-cost}

\Cref{tab:supp-cost} reports the inference time of the methods of \cref{tab:main}, measured with the inference
configuration of \cref{sec:supp-eval} on a single NVIDIA B200 GPU, one query at a time.
We time one round of a query: 20 sampling steps that yield 16 frames.
The time covers the selection of the context, that is, the ranking of the candidates of the experience bank, and
sampling, that is, the denoising loop.
The passes of the VAE and the loading of video frames from disk are not included.

Selection takes 0.06\,s per round, less than 1\% of the total, and the learned selector costs the same as
the fixed weights.
Both DejaWorld variants{} and Recent-8 take the same time, since all three read a context of eight
segments: the cost is set by the context budget, not by where the segments come from.
SyncWorld w/ calib.\ additionally requires a calibration episode recorded in the evaluation setup.

\begin{table*}[t]
  \centering
  \footnotesize
  \setlength{\tabcolsep}{5pt}
  \setlength{\tabcolsep}{3pt}\begin{tabular}{l cc c c}
    \toprule
    Method & Selection & Sampling & Total & Per step \\
    \midrule
    SyncWorld w/o calib. & -- & 9.11 & 9.11 & 0.455 \\
    SyncWorld w/ calib. & -- & 9.17 & 9.17 & 0.458 \\
    Recent-8 & -- & 12.90 & 12.90 & 0.645 \\
    \midrule
    \fixedsel{} & 0.05 & 12.88 & 12.93 & 0.644 \\
    DejaWorld (ours) & 0.06 & 12.89 & 12.95 & 0.644 \\
    \bottomrule
  \end{tabular}
  \caption{Inference time of one round in seconds on LIBERO-Pro2.0, on one NVIDIA B200 GPU. A round consists of 20
    sampling steps and yields 16 frames. ``Total'' sums selection and sampling; the passes of the VAE and the loading
    of video frames are not included. ``Per step'' is the time of one sampling step. Each entry is the median over 25
    queries.}
  \label{tab:supp-cost}
\end{table*}

\Cref{tab:supp-cost-bank} repeats the measurement for DejaWorld with experience banks of 0 to 64 episodes, on sets of
the scaling experiment (\cref{sec:exp-scaling}) and with 12 queries per bank size.
The total stays within 2\% over all bank sizes, since the context budget is fixed at $K = 8$.
Selection scores every candidate segment of the bank, so its time grows with the bank, and it stays below
0.2\,s per round at 64 episodes.

\begin{table*}[t]
  \centering
  \footnotesize
  \setlength{\tabcolsep}{6pt}
  \begin{tabular}{r cc cc}
    \toprule
    & \multicolumn{2}{c}{LIBERO-Pro2.0} & \multicolumn{2}{c}{AnchorZ} \\
    \cmidrule(lr){2-3} \cmidrule(lr){4-5}
    Episodes in the bank & Selection & Total & Selection & Total \\
    \midrule
    0 & 0.01 & 12.94 & 0.02 & 12.95 \\
    4 & 0.02 & 13.03 & 0.02 & 13.08 \\
    8 & 0.03 & 13.07 & 0.02 & 13.08 \\
    16 & 0.06 & 13.11 & 0.03 & 13.07 \\
    32 & 0.07 & 13.09 & 0.06 & 13.10 \\
    64 & 0.18 & 13.19 & 0.11 & 13.14 \\
    \bottomrule
  \end{tabular}
  \caption{Inference time of DejaWorld for one round in seconds against the size of the experience bank, with $K = 8$ on
    one NVIDIA B200 GPU. Columns as in \cref{tab:supp-cost}; each entry is the median over 12 queries. With an empty
    bank, the segments of the current episode are repeated to fill the eight slots of the context.}
  \label{tab:supp-cost-bank}
\end{table*}

\begin{figure}[h]
  \centering
  \includegraphics[width=0.62\linewidth]{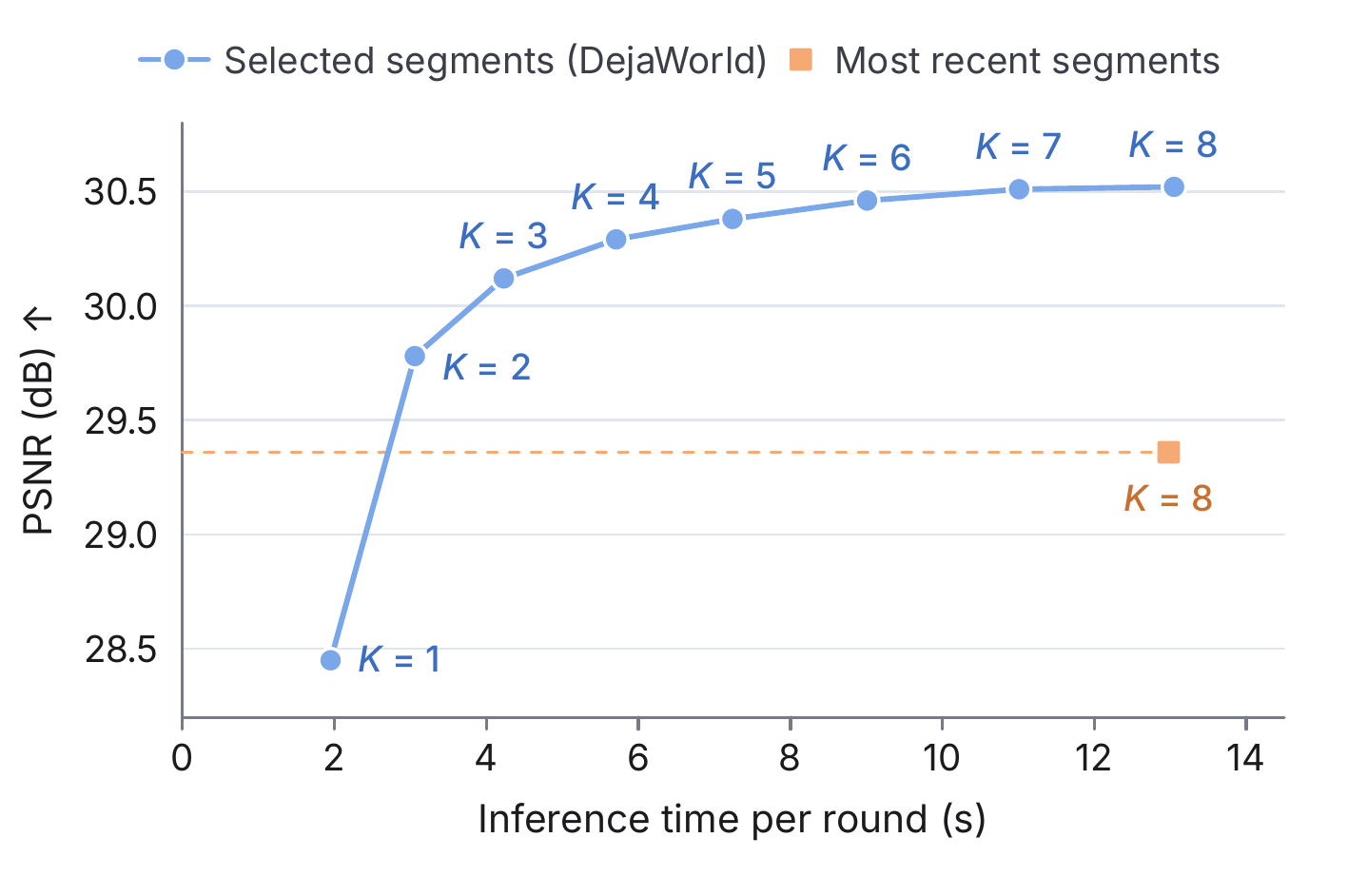}
  \caption{PSNR of DejaWorld against its inference time per round for context budgets $K = 1$ to $8$
    (\cref{tab:supp-cost-k}). The square marks the same model reading the eight most recent segments of the current
    episode.}
  \label{fig:supp-kcost}
\end{figure}

\Cref{tab:supp-cost-k} varies the context budget of DejaWorld from one to eight segments on a set of 100 queries of
LIBERO-Pro2.0, recorded under five camera rigs, with 12 timed queries per budget.
The time of a sampling step grows faster than linearly with the budget, from 0.09\,s at $K = 1$ to 0.65\,s at
$K = 8$.
Beyond the trained budget, we repeat the eight segments of a query to 16 and 32 segments, which measures the cost
only: the time rises to 36\,s and 113\,s per round, 2.7 and 8.7 times that of $K = 8$.
\Cref{fig:supp-kcost} plots PSNR against the time.
PSNR rises quickly with the first segments and then levels off: from $K = 4$ to $K = 8$, it gains 0.23\,dB while the
time more than doubles.
With two selected segments, DejaWorld already reaches a higher PSNR than the same model reading the eight most recent
segments of the current episode, at about a quarter of the time.

\begin{table}[h]
  \centering
  \footnotesize
  \setlength{\tabcolsep}{5pt}
  \begin{tabular}{l ccc}
    \toprule
    Context & Per step & Total & PSNR$\uparrow$ \\
    \midrule
    Selected, $K = 1$ & 0.094 & 1.95 & 28.45 \\
    Selected, $K = 2$ & 0.150 & 3.06 & 29.78 \\
    Selected, $K = 3$ & 0.207 & 4.23 & 30.12 \\
    Selected, $K = 4$ & 0.283 & 5.71 & 30.29 \\
    Selected, $K = 5$ & 0.359 & 7.24 & 30.38 \\
    Selected, $K = 6$ & 0.447 & 9.01 & 30.46 \\
    Selected, $K = 7$ & 0.547 & 11.01 & 30.51 \\
    Selected, $K = 8$ & 0.649 & 13.05 & 30.52 \\
    \midrule
    Most recent, $K = 8$ & 0.649 & 12.98 & 29.36 \\
    \bottomrule
  \end{tabular}
  \caption{Inference time of DejaWorld for one round in seconds and PSNR against the context budget $K$, on one
    NVIDIA B200 GPU. Columns as in \cref{tab:supp-cost}; times are medians over 12 queries, and PSNR is the mean over
    the 100 queries of the set under the two-round protocol of the main experiments. ``Most recent'' is the same
    model reading the eight most recent segments of the current episode.}
  \label{tab:supp-cost-k}
\end{table}

\subsection{Longer Rollouts}
\label{sec:supp-long}

The experiments of the main paper predict two rounds.
\Cref{tab:supp-long} extends the rollout to five rounds, that is, 80 generated frames.
Every round starts from the last generated frame of the round before it, and the models that retrieve build their
context again at this frame, as in the second round of the main experiments (\cref{sec:supp-eval}).
A query of \cref{tab:main} is kept if its episode continues for 80 frames after the anchor frame, which removes most
releases at the end of an episode.
We evaluate the 117 such queries of seven setups of LIBERO-Pro2.0 and the 103 such queries of AnchorZ.

The PSNR of every model falls from round to round, as each round continues from generated frames.
DejaWorld is the most accurate model in every round.
On LIBERO-Pro2.0, its margin over Recent-8 grows from 1.4\,dB in the first round to 3.3\,dB in the fifth, and its
margin over \fixedselmid{} from 1.0\,dB to 1.6\,dB, while its margin over SyncWorld w/ calib.\ stays at
about 2.6\,dB.
On AnchorZ, all three margins grow with the rounds: from 2.0\,dB to 3.2\,dB over Recent-8, from 0.6\,dB to 1.6\,dB
over \fixedselmid{}, and from 1.4\,dB to 2.7\,dB over SyncWorld w/o calib.

\begin{table*}[t]
  \centering
  \footnotesize
  \setlength{\tabcolsep}{6pt}
  \begin{tabular}{l ccccc ccc}
    \toprule
    & \multicolumn{5}{c}{PSNR$\uparrow$ in round} & \multicolumn{3}{c}{All 81 frames} \\
    \cmidrule(lr){2-6} \cmidrule(lr){7-9}
    Method & 1 & 2 & 3 & 4 & 5 & PSNR$\uparrow$ & SSIM$\uparrow$ & LPIPS$\downarrow$ \\
    \midrule
    \multicolumn{9}{l}{\emph{LIBERO-Pro2.0, 117 queries}} \\
    SyncWorld w/ calib. & 30.64 & 24.95 & 23.32 & 22.17 & 21.44 & 24.58 & 0.867 & 0.099 \\
    Recent-8 & 31.76 & 25.01 & 22.94 & 21.62 & 20.69 & 24.49 & 0.866 & 0.106 \\
    \fixedsel{} & 32.17 & 26.18 & 24.35 & 23.22 & 22.41 & 25.74 & 0.876 & 0.082 \\
    DejaWorld (ours) & \textbf{33.19} & \textbf{27.60} & \textbf{25.87} & \textbf{24.75} & \textbf{24.01} & \textbf{27.16} & \textbf{0.890} & \textbf{0.063} \\
    \midrule
    \multicolumn{9}{l}{\emph{AnchorZ, 103 queries}} \\
    SyncWorld w/o calib. & 28.76 & 22.25 & 20.20 & 18.65 & 17.51 & 21.56 & 0.825 & 0.183 \\
    Recent-8 & 28.12 & 21.68 & 19.68 & 18.11 & 17.01 & 21.01 & 0.818 & 0.191 \\
    \fixedsel{} & 29.51 & 23.07 & 21.22 & 19.69 & 18.64 & 22.51 & 0.838 & 0.161 \\
    DejaWorld (ours) & \textbf{30.15} & \textbf{24.34} & \textbf{22.65} & \textbf{21.20} & \textbf{20.20} & \textbf{23.79} & \textbf{0.852} & \textbf{0.125} \\
    \bottomrule
  \end{tabular}
  \caption{Rollouts of five rounds. Each model predicts five consecutive rounds of 16 steps from an anchor frame; the
    PSNR of a round is computed over its 16 frames, with the anchor frame counted in the first round, and all metrics
    are averaged over the three cameras.}
  \label{tab:supp-long}
\end{table*}

\subsection{Physical Correctness of Predictions}
\label{sec:supp-outcome}

The image metrics of \cref{tab:main} compare frames.
They do not say whether a prediction shows the right consequence of an action, so we also read the predictions for
what happens to the manipulated object: where it ends, and whether a grasped object leaves with the gripper or stays
behind.

We first measure where the object ends.
On the LIBERO-Pro2.0 queries of \cref{tab:main}, we track the manipulated object through the two predicted rounds of
a third-person camera with SAM~2~\cite{ravi2024sam2}, starting from the simulator's mask in the anchor frame.
The end-position error is the distance between the object's position at the end of the prediction and its position
in the simulator, in units of the object size; an object that disappears from the prediction counts as the largest
error.
Of the 585 queries, 546 show the object in a third-person camera at the end: 196 grasps, 348 releases, and 2 pushes.

\begin{table}[t]
  \centering
  \footnotesize
  \setlength{\tabcolsep}{3.5pt}
  \begin{tabular}{l ccc c}
    \toprule
    & \multicolumn{3}{c}{End-position error\,$\downarrow$} & \\
    \cmidrule(lr){2-4}
    Method & All & Grasp & Release & Left behind\,$\downarrow$ \\
    \midrule
    SyncWorld w/ calib. & 0.25 & 0.26 & 0.24 & 8.8 \\
    Recent-8 & 0.27 & 0.23 & 0.29 & 6.2 \\
    \midrule
    \fixedsel{} & 0.16 & 0.16 & \textbf{0.16} & \textbf{2.6} \\
    DejaWorld (ours) & \textbf{0.14} & \textbf{0.13} & \textbf{0.16} & \textbf{2.6} \\
    \midrule
    Ground-truth video & 0.03 & 0.04 & 0.02 & 0.0 \\
    \bottomrule
  \end{tabular}
  \caption{End position of the manipulated object after two rounds, on the 546 LIBERO-Pro2.0 queries of
    \cref{tab:main} whose object remains in view (196 grasps, 348 releases, and 2 pushes). The error is the distance
    between the predicted and the simulated end position in object sizes, as the median over the queries; an object
    that disappears counts as the largest error. ``Left behind'': share of the 194 objects that move by more than one
    object size and that the prediction keeps at their starting place, in \%. The last row reads the ground-truth
    videos.}
  \label{tab:supp-endstate}
\end{table}

\Cref{tab:supp-endstate} reports the results.
DejaWorld places the object most accurately, with a median error of 0.14 object sizes against 0.25 to 0.27 for
SyncWorld w/ calib.\ and Recent-8 and 0.16 for \fixedselmid{}.
Of the 194 objects that move by more than one object size, both DejaWorld variants leave{} 2.6\% at their starting
place, against 6.2\% for Recent-8 and 8.8\% for SyncWorld w/ calib.

We then test the outcome of a grasp.
The grasps among the queries of \cref{tab:main} all carry their object, so this analysis adds grasps that miss.
The queries come from the LIBERO-Pro2.0 episodes whose replay does not complete the task, which belong to no setup.
In these episodes, the gripper sometimes closes next to an object and leaves without it.
A query starts shortly before the gripper closes and spans five rounds (81 frames), so that a held object has
time to leave its place.
The simulator states label each query: the object is \emph{carried} if the gripper holds it and it ends at least
5\,cm from its place, and \emph{missed} if it never moves by more than 2\,cm while the gripper moves away.
For a missed grasp, the miss distance is the distance from the tool centre to the surface of the object as the
fingers close.
We balance the set over objects and distances: each object contributes at most five missed grasps in each of three
ranges of the miss distance (\cref{tab:supp-outcome}) and as many carried grasps as missed ones, so that the object
does not reveal the outcome.
This gives 105 queries of 11 objects, 53 missed and 52 carried, and the experience bank of a query is the 32
episodes of its setup.

We read a prediction with the same tracking.
The prediction shows the object carried if its mask ends more than half an object size from its place, and lost if
the mask disappears.
A \emph{fake success} is a missed grasp whose prediction shows the object carried.
On the ground-truth videos, this reading agrees with the simulator in 104 of the 105 queries and loses the object in
one.

\Cref{tab:supp-outcome} reports the results.
No model shows a carried object when the gripper closes 3\,cm or more from it, and the fake successes concentrate on
misses of less than 1\,cm.
DejaWorld has the fewest fake successes, 11.3\% against 15.1 to 28.3\%, and loses a carried object least often.
Over missed and carried grasps together, all models read 75 to 83\% of the outcomes right.

\begin{table}[t]
  \centering
  \footnotesize
  \setlength{\tabcolsep}{3.5pt}
  \begin{tabular}{l cccc c}
    \toprule
    & \multicolumn{4}{c}{Fake success\,$\downarrow$, by miss distance} & \\
    \cmidrule(lr){2-5}
    Method & $<$1\,cm & 1--3\,cm & 3--10\,cm & All & Lost\,$\downarrow$ \\
    \midrule
    SyncWorld w/ calib. & 53.3 & 5.9 & 0.0 & 17.0 & 3.8 \\
    Recent-8 & 53.3 & \textbf{0.0} & 0.0 & 15.1 & 5.8 \\
    \midrule
    \fixedsel{} & 66.7 & 29.4 & 0.0 & 28.3 & 5.8 \\
    DejaWorld (ours) & \textbf{26.7} & 11.8 & 0.0 & \textbf{11.3} & \textbf{1.9} \\
    \midrule
    Ground-truth video & 0.0 & 0.0 & 0.0 & 0.0 & 1.9 \\
    \bottomrule
  \end{tabular}
  \caption{Outcome of a grasp as shown by the predictions, in \%, on 105 LIBERO-Pro2.0 queries of five rounds.
    ``Fake success'': share of the missed grasps whose prediction shows the object carried, by the distance between
    the tool centre and the object as the fingers close (15, 17, and 21 queries) and over all 53. ``Lost'': share of
    the 52 carried objects that the prediction loses. The last row reads the ground-truth videos.}
  \label{tab:supp-outcome}
\end{table}

\subsection{Composition of the Experience Bank}
\label{sec:supp-composition}

\Cref{sec:exp-scaling} varies the size of the experience bank.
Here we fix its size and vary its content, to see which experience the gains come from.
We use setups that hold a single task: two of LIBERO-Pro2.0, two of ManiSkill, and three of AnchorZ, with 60, 60,
and 96 queries.
The bank of a query holds the observed prefix of its own episode and 16 other episodes of one kind, none of which
contains a query: episodes of the same task in the same setup; episodes of other tasks in the same setup, that is,
with the same scene, robot, and cameras; for LIBERO-Pro2.0, episodes of other scenes recorded with the robot and
cameras of the setup; and episodes of another setup.
In the simulated datasets, the last kind are the other-scene or other-task episodes rendered under the cameras of
another setup; for AnchorZ, they are 16 episodes of one DROID~\cite{khazatsky2024droid} setup that are not part of
the training data.
The model, the context budget of $K = 8$ segments, and the two-round evaluation are those of \cref{sec:exp-scaling}.

A bank of another setup can enter in two ways.
When the cameras of its episodes are known, the same-setup check of \cref{sec:supp-bank-impl} admits none of their
segments: the context of every one of the 216 queries is identical to its context without a bank, and so is the
prediction.
\Cref{tab:supp-composition} reports the harder case, in which the foreign episodes are entered into the bank as if
they had been recorded under the cameras of the query, so that the check passes.

\begin{table*}[t]
  \centering
  \footnotesize
  \setlength{\tabcolsep}{4pt}
  \begin{tabular}{l ccc c ccc}
    \toprule
    & & & & & \multicolumn{3}{c}{Context segments} \\
    \cmidrule(lr){6-8}
    Other episodes in the bank & PSNR$\uparrow$ & SSIM$\uparrow$ & LPIPS$\downarrow$ & $\Delta$PSNR & Own & Bank & Replaced \\
    \midrule
    \multicolumn{8}{l}{\emph{LIBERO-Pro2.0, 60 queries}} \\
    None & 30.11 & 0.923 & 0.037 & -- & 6.7 & 0.0 & -- \\
    Same task & \textbf{31.60} & \textbf{0.935} & \textbf{0.027} & $+$1.49 & 3.1 & 5.0 & 3.7 \\
    Other task, same scene & 30.29 & 0.924 & 0.036 & $+$0.18 & 6.6 & 1.5 & 0.2 \\
    Other scenes & 30.30 & 0.924 & 0.036 & $+$0.19 & 6.5 & 1.5 & 0.2 \\
    Another setup & 30.20 & 0.924 & 0.036 & $+$0.09 & 6.6 & 1.4 & 0.1 \\
    \midrule
    \multicolumn{8}{l}{\emph{ManiSkill, 60 queries}} \\
    None & 25.43 & 0.806 & 0.079 & -- & 7.0 & 0.0 & -- \\
    Same task & \textbf{26.65} & \textbf{0.824} & \textbf{0.061} & $+$1.22 & 4.1 & 3.9 & 2.9 \\
    Other tasks, same scene & 25.66 & 0.809 & 0.075 & $+$0.23 & 6.6 & 1.4 & 0.4 \\
    Another setup & 25.50 & 0.806 & 0.077 & $+$0.07 & 7.0 & 1.0 & 0.0 \\
    \midrule
    \multicolumn{8}{l}{\emph{AnchorZ, 96 queries}} \\
    None & 25.16 & 0.865 & 0.130 & -- & 4.7 & 0.0 & -- \\
    Same task & \textbf{26.87} & \textbf{0.886} & \textbf{0.096} & $+$1.71 & 1.4 & 6.6 & 3.3 \\
    Other tasks, same scene & 25.46 & 0.868 & 0.127 & $+$0.30 & 4.6 & 3.4 & 0.1 \\
    Another setup & 25.15 & 0.866 & 0.129 & 0.00 & 4.7 & 3.3 & 0.0 \\
    \bottomrule
  \end{tabular}
  \caption{Content of the experience bank at a fixed size of 16 other episodes, with the same parameters and a
    context of $K = 8$ segments in every row. $\Delta$PSNR is the gain over the bank without other episodes.
    ``Own'' and ``Bank'' count the segments of the first-round context that come from the query's own episode and
    from the other episodes; ``Replaced'' counts the own segments of the context without other episodes that the
    bank displaces. The episodes of another setup are entered as if recorded under the cameras of the query; with
    their true cameras, no segment of them is admitted and every prediction equals the first row. Metrics are
    averaged over the three cameras.}
  \label{tab:supp-composition}
\end{table*}

The gain follows the relation between the bank and the query.
Episodes of the same task raise PSNR by 1.5, 1.2, and 1.7\,dB on the three datasets.
Episodes of other tasks in the same setup raise it by 0.2 to 0.3\,dB, and in LIBERO-Pro2.0, episodes of other scenes
give the same gain as another task of the same scene.
Episodes of another setup leave the prediction within 0.1\,dB of the prediction without them.

The context shows how the selector uses each bank.
Without other episodes, the prefix of the query's episode fills 6.7, 7.0, and 4.7 of the eight slots on average,
since a context holds fewer than $K$ segments when the bank offers fewer (\cref{sec:supp-bank-impl}).
With episodes of the same task, the context is full, and 5.0, 3.9, and 6.6 of its segments come from them.
These segments do more than fill the open slots: they displace 3.7, 2.9, and 3.3 segments of the own prefix that the
context contains without them, and they come from 4.6, 3.7, and 5.7 different episodes per context.
With every other kind of bank, about as many segments enter as there are open slots, and at most 0.4 own segments
are displaced: the selector ranks the own prefix above unrelated experience and reads such experience only where a
slot would stay empty.
In the simulated datasets, a third to a half of the queries then read no bank segment at all.
On AnchorZ, the 3.3 segments of another setup fill every open slot and leave the PSNR unchanged, so the gains of the
other rows come from the content of the retrieved segments, not from a longer context.

\subsection{Order of the Experience Bank}
\label{sec:supp-order}

In \cref{sec:exp-scaling}, the episodes enter the experience bank in one fixed random order.
We repeat the experiment under two further random orders, with the same parameters, queries, and context budget.
\Cref{tab:supp-order} reports the mean and the standard deviation of PSNR over the three orders.
Under each of the three orders, PSNR rises with every increase of the bank on all three datasets.
The order matters most for small banks on AnchorZ, where PSNR at $N = 4$ ranges from 25.18 to 25.79\,dB; at
$N = 32$, the three orders differ by less than 0.1\,dB on every dataset.
At $N = 64$ the bank holds all or nearly all of the available episodes under every order, so the table stops at
$N = 32$; the three orders then differ by at most 0.04\,dB.

\begin{table}[t]
  \centering
  \footnotesize
  \setlength{\tabcolsep}{5pt}
  \begin{tabular}{r ccc}
    \toprule
    $N$ & LIBERO-Pro2.0 & ManiSkill & AnchorZ \\
    \midrule
    0 & 28.90 & 25.56 & 24.98 \\
    4 & 29.62 $\pm$ 0.02 & 26.02 $\pm$ 0.07 & 25.53 $\pm$ 0.31 \\
    8 & 29.77 $\pm$ 0.06 & 26.16 $\pm$ 0.06 & 25.73 $\pm$ 0.29 \\
    16 & 29.97 $\pm$ 0.06 & 26.25 $\pm$ 0.07 & 26.03 $\pm$ 0.15 \\
    32 & 30.09 $\pm$ 0.05 & 26.43 $\pm$ 0.04 & 26.46 $\pm$ 0.03 \\
    \bottomrule
  \end{tabular}
  \caption{PSNR of DejaWorld against the number $N$ of other episodes in the experience bank, as mean and standard
    deviation over three random orders of the episodes, with the queries and settings of \cref{tab:scaling}.
    Without other episodes the bank does not depend on the order. PSNR is averaged over the three cameras.}
  \label{tab:supp-order}
\end{table}

\subsection{Results per Camera}
\label{sec:supp-camera}

\Cref{tab:main} reports every metric as the mean over the three cameras of a set.
\Cref{tab:supp-camera} gives the metrics on each camera for LIBERO-Pro2.0, AnchorZ, and RoboDojo-Real, with the
models, queries, and settings of \cref{tab:main}.
DejaWorld is the most accurate model on every camera and in every metric.
Its PSNR gain over \fixedselmid{} is between 1.08 and 1.13\,dB on the cameras of LIBERO-Pro2.0, between 0.79 and
0.99\,dB on AnchorZ, and between 0.14 and 0.43\,dB on RoboDojo-Real.
The wrist camera is the hardest view for every single-arm model, with a PSNR about 7 to 11\,dB below that of the
third-person cameras.
It is also the view on which DejaWorld gains the most over SyncWorld: 1.7\,dB on LIBERO-Pro2.0 with a calibration
episode and 2.3\,dB on AnchorZ, against 1.2 to 1.4\,dB on the third-person cameras.

\begin{table*}[t]
  \centering
  \footnotesize
  \setlength{\tabcolsep}{2.8pt} \begin{tabular}{l ccc ccc ccc}
    \toprule
    & \multicolumn{3}{c}{PSNR$\uparrow$} & \multicolumn{3}{c}{SSIM$\uparrow$} & \multicolumn{3}{c}{LPIPS$\downarrow$} \\
    \cmidrule(lr){2-4} \cmidrule(lr){5-7} \cmidrule(lr){8-10}
    Method & Third 1 & Third 2 & Wrist & Third 1 & Third 2 & Wrist & Third 1 & Third 2 & Wrist \\
    \midrule
    \multicolumn{10}{l}{\emph{LIBERO-Pro2.0, 585 queries}} \\
    SyncWorld w/o calib. & 31.29 & 31.74 & 23.58 & 0.948 & 0.951 & 0.823 & 0.020 & 0.018 & 0.102 \\
    SyncWorld w/ calib. & 31.42 & 31.73 & 24.19 & 0.948 & 0.951 & 0.835 & 0.020 & 0.018 & 0.087 \\
    Recent-8 & 31.09 & 31.23 & 24.15 & 0.947 & 0.948 & 0.843 & 0.022 & 0.021 & 0.095 \\
    \fixedsel{} & 31.78 & 31.89 & 24.78 & 0.950 & 0.951 & 0.847 & 0.018 & 0.018 & 0.078 \\
    DejaWorld (ours) & \textbf{32.86} & \textbf{33.01} & \textbf{25.91} & \textbf{0.956} & \textbf{0.957} & \textbf{0.871} & \textbf{0.016} & \textbf{0.015} & \textbf{0.065} \\
    \midrule
    \multicolumn{10}{l}{\emph{AnchorZ, 200 queries}} \\
    SyncWorld w/o calib. & 27.32 & 29.85 & 18.77 & 0.927 & 0.949 & 0.738 & 0.044 & 0.042 & 0.267 \\
    Recent-8 & 26.87 & 28.05 & 18.12 & 0.919 & 0.937 & 0.729 & 0.049 & 0.056 & 0.301 \\
    \fixedsel{} & 27.88 & 30.30 & 20.08 & 0.931 & 0.947 & 0.760 & 0.037 & 0.039 & 0.232 \\
    DejaWorld (ours) & \textbf{28.68} & \textbf{31.09} & \textbf{21.07} & \textbf{0.937} & \textbf{0.953} & \textbf{0.777} & \textbf{0.034} & \textbf{0.036} & \textbf{0.196} \\
    \midrule
    Method & Head & Left & Right & Head & Left & Right & Head & Left & Right \\
    \midrule
    \multicolumn{10}{l}{\emph{RoboDojo-Real, 600 queries}} \\
    Recent-8 & 22.28 & 24.02 & 21.66 & 0.874 & 0.853 & 0.826 & 0.098 & 0.198 & 0.249 \\
    \fixedsel{} & 22.92 & 24.44 & 23.19 & 0.880 & 0.866 & 0.847 & 0.078 & 0.163 & 0.204 \\
    DejaWorld (ours) & \textbf{23.35} & \textbf{24.58} & \textbf{23.46} & \textbf{0.886} & \textbf{0.871} & \textbf{0.850} & \textbf{0.074} & \textbf{0.160} & \textbf{0.202} \\
    \bottomrule
  \end{tabular}
  \caption{Results of \cref{tab:main} on each camera, with a context of $K = 8$ segments and two rounds per query.
    Third~1 and Third~2 are the two third-person cameras of the single-arm sets; Head, Left, and Right are the head
    camera and the left and right wrist cameras of the bimanual robot.
    Best in bold.}
  \label{tab:supp-camera}
\end{table*}

\section{Failure Cases}
\label{sec:supp-failure}

We ranked the queries of LIBERO-Pro2.0 and AnchorZ by PSNR and by the prediction error on the pixels where the object
changes, and inspected the lowest-ranked queries.
This section describes two representative failures.

\subsection{Typical outcome in place of a rare one}

\begin{figure}[h]
  \centering
  \includegraphics[width=0.62\linewidth]{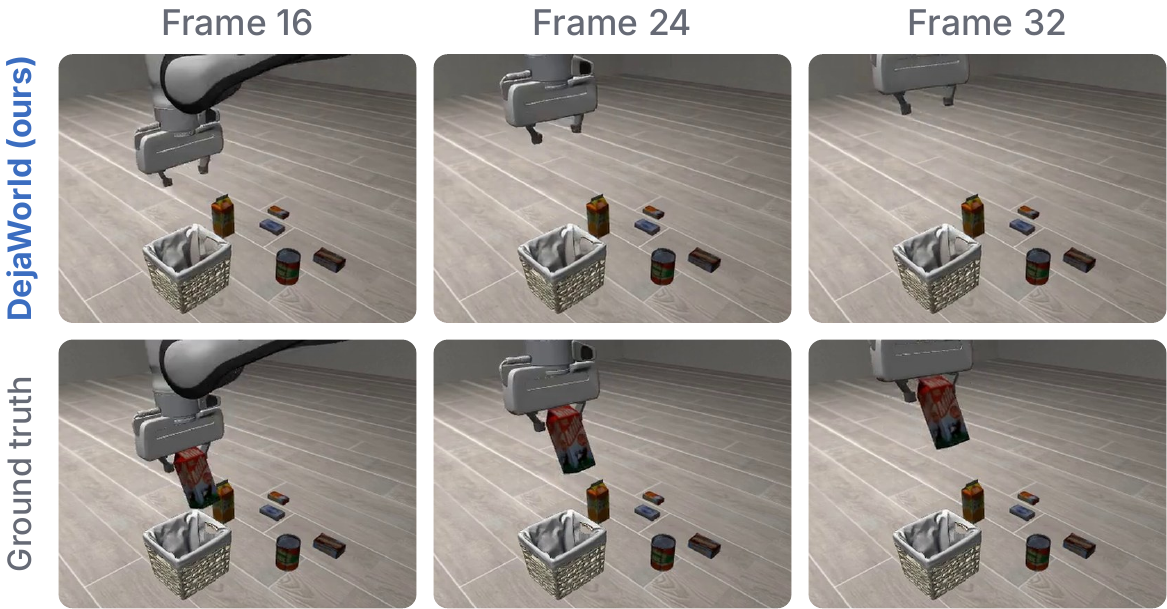}
  \caption{A typical outcome in place of a rare one. Three frames of the prediction above the same frames of the
    ground truth, in one third-person view. In the ground truth, the milk carton sticks to the opening gripper and
    leaves the basket again; DejaWorld predicts that it drops into the basket.}
  \label{fig:supp-failure-rare}
\end{figure}

In the LIBERO-Pro2.0 query of \cref{fig:supp-failure-rare}, the milk carton sticks to the opening gripper and is
carried back out of the basket, an unusual outcome of this task.
DejaWorld predicts the common outcome, in which the carton drops into the basket, as the retrieved segments of the
same task show; Recent-8 and \fixedselmid{} predict the same.

\subsection{Appearance copied from the context}

\begin{figure}[h]
  \centering
  \includegraphics[width=0.62\linewidth]{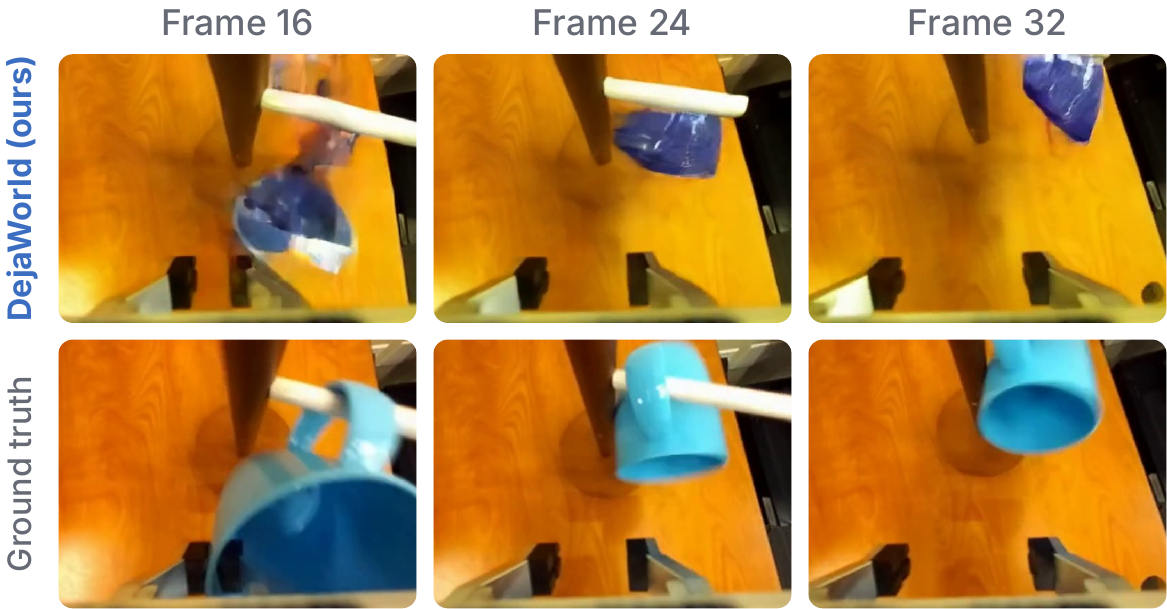}
  \caption{An appearance copied from the context. Three frames of the prediction above the same frames of the ground
    truth, in the wrist view. The light-blue mug turns dark blue in the prediction, the color of the mug in every
    retrieved segment.}
  \label{fig:supp-failure-copied}
\end{figure}

This failure is specific to retrieval.
When all retrieved segments show a similar but different object, the prediction can take on its appearance.
In the AnchorZ query of \cref{fig:supp-failure-copied}, the light-blue mug turns dark blue, the color of the mug in
every retrieved segment.
Recent-8, which reads only the current episode, keeps the light blue.

\section{Additional Qualitative Results}
\label{sec:supp-qual}

The project page (\url{https://dejaworld.github.io}) contains videos that complement the figures of the main paper:
predictions next to the ground truth on unseen setups, and predictions of one query as the experience bank grows
(\cref{sec:exp-scaling}).

\end{document}